\documentclass[11pt]{article}

\usepackage[numbers,sort&compress]{natbib}          %

\usepackage[letterpaper,margin=1in]{geometry}
\usepackage{authblk}

\usepackage[utf8]{inputenc} %
\usepackage[T1]{fontenc}    %
\usepackage{hyperref}       %
\usepackage{url}            %
\usepackage{booktabs}       %
\usepackage{longtable}      %
\usepackage{amsfonts}       %
\usepackage{nicefrac}       %
\usepackage{microtype}      %
\usepackage{xcolor}         %
\usepackage{pifont}         %
\usepackage{graphicx}
\usepackage{amsmath}
\usepackage{amssymb}
\usepackage{amsthm}
\usepackage{bbm}
\usepackage{comment}
\usepackage{mathrsfs}
\usepackage{mathtools}
\usepackage{enumitem} 
\usepackage{xparse}
\usepackage{bm}
\usepackage{algorithm}
\usepackage{algpseudocode}

\usepackage{placeins}

\usepackage[capitalize,noabbrev,nameinlink]{cleveref}
\crefname{equation}{}{}

\usepackage[disable]{todonotes}

\newcommand{\R}{\mathbb{R}}
\newcommand{\N}{\mathbb{N}}

\newcommand{\Borel}{\mathcal{B}}

\newcommand{\qandq}{\quad\text{and}\quad}

\makeatletter
\newcommand{\vast}{\bBigg@{3.5}}
\newcommand{\Vast}{\bBigg@{4}}
\makeatother

\newcommand{\idMatrix}[1]{\mathbb{I}_{#1}}

\usepackage{mathtools}

\DeclarePairedDelimiter{\pr}{(}{)}

\DeclarePairedDelimiter{\br}{[}{]}

\DeclarePairedDelimiter{\abs}{\lvert}{\rvert}

\DeclarePairedDelimiter{\norm}{\lVert}{\rVert}

\DeclarePairedDelimiterXPP\pnorm[2]{}\lVert\rVert{_{#1}}{#2}

\DeclareFontFamily{U}{matha}{\hyphenchar\font45}
\DeclareFontShape{U}{matha}{m}{n}{
<-6> matha5 <6-7> matha6 <7-8> matha7
<8-9> matha8 <9-10> matha9
<10-12> matha10 <12-> matha12
}{}
\DeclareSymbolFont{matha}{U}{matha}{m}{n}

\DeclareFontFamily{U}{mathx}{\hyphenchar\font45}
\DeclareFontShape{U}{mathx}{m}{n}{
<-6> mathx5 <6-7> mathx6 <7-8> mathx7
<8-9> mathx8 <9-10> mathx9
<10-12> mathx10 <12-> mathx12
}{}
\DeclareSymbolFont{mathx}{U}{mathx}{m}{n}

\DeclareMathDelimiter{\vvvert}{0}{matha}{"7E}{mathx}{"17}

\DeclareMathDelimiter{\ldbr}{0}{matha}{"76}{mathx}{"30}
\DeclareMathDelimiter{\rdbr}{0}{matha}{"77}{mathx}{"38}

\providecommand\cond{}
\newcommand{\conditionSymbol}[1][]{#1\vert\mathopen{}}
\DeclarePairedDelimiterX\expbr[1]{[}{]}{%
	\renewcommand\cond{\conditionSymbol[\delimsize]}
	#1
}
\NewDocumentCommand{\expbrbreakable}{s O{} m}{%
	\begingroup
	\renewcommand\cond{\conditionSymbol[]}%
	\IfBooleanTF{#1}{%
		\Biggl[#3\Biggr]%
	}{%
		\IfNoValueTF{#2}{%
			\Biggl[#3\Biggr]%
		}{%
			\renewcommand\cond{\conditionSymbol[#2]}%
			\mathopen{#2[}#3\mathclose{#2]}%
		}%
	}%
	\endgroup
}
\NewDocumentCommand{\E}{s O{} m}{%
	\mathbb E\IfValueTF{#2}{_{#2}}{}%
	\IfBooleanTF{#1}{\mkern-2mu\expbrbreakable*{#3}}{\expbrbreakable{#3}}%
}
\NewDocumentCommand{\bE}{O{} m}{\mathbb E\IfValueTF{#1}{_{#1}}{}\mkern-1mu\expbr[\big]{#2}}
\NewDocumentCommand{\bbE}{O{} m}{\mathbb E\IfValueTF{#1}{_{#1}}{}\mkern-1mu\expbr[\Big]{#2}}
\NewDocumentCommand{\bbbE}{O{} m}{\mathbb E\IfValueTF{#1}{_{#1}}{}\mkern-2mu\expbr[\bigg]{#2}}
\NewDocumentCommand{\bbbbE}{O{} m}{\mathbb E\IfValueTF{#1}{_{#1}}{}\mkern-2mu\expbr[\Bigg]{#2}}

\DeclarePairedDelimiterXPP{\Exp}[2]{\mathbb{E}_{#1}}{[}{]}{}{#2}

\makeatletter
\ExplSyntaxOn
\seq_new:N \g_abbrs
\prop_new:N \g_abbr_counts
\tl_new:N \l_abbr_count_tl

\NewDocumentCommand{\abbr}{s m m O{#2} m m O{#5}}{
    \expandafter\newcommand\csname#4\endcsname[1][]{
        \seq_if_in:NnTF \g_abbrs {#2} {
            \prop_get:NnN \g_abbr_counts {#2} \l_abbr_count_tl
            \prop_gput:Nnx \g_abbr_counts {#2} {\int_eval:n {\l_abbr_count_tl + 1}}
            \hyperref[#2]{#2}
        } {
            \seq_gput_left:Nn \g_abbrs {#2}
            \prop_gput:Nnn \g_abbr_counts {#2} {1}
            \expandafter\gdef\csname#2@def\endcsname{#3}
            \phantomsection\label{#2}
            \IfBooleanTF{#1}
              {\hyperref[#2]{#2}~(\str_if_eq:nnTF{##1}{}{#3}{##1})}
              {\str_if_eq:nnTF{##1}{}{\emph{#3}}{##1}~(\hyperref[#2]{#2})}
        }
    }
    \expandafter\newcommand\csname#7\endcsname[1][]{
        \seq_if_in:NnTF \g_abbrs {#2} {
            \prop_get:NnN \g_abbr_counts {#2} \l_abbr_count_tl
            \prop_gput:Nnx \g_abbr_counts {#2} {\int_eval:n {\l_abbr_count_tl + 1}}
            \hyperref[#2]{#5}
        } {
            \expandafter\gdef\csname#2@def\endcsname{#6}
            \seq_gput_left:Nn \g_abbrs {#2}
            \prop_gput:Nnn \g_abbr_counts {#2} {1}
            \phantomsection\label{#2}
            \IfBooleanTF{#1}
              {\hyperref[#2]{#5}~(\str_if_eq:nnTF{##1}{}{#6}{##1})}
              {\str_if_eq:nnTF{##1}{}{\emph{#6}}{##1}~(\hyperref[#2]{#5})}
        }
    }
}

\ExplSyntaxOff
\makeatother

\abbr{ANN}{artificial neural network}{ANNs}{artificial neural networks}
\abbr{PDE}{partial differential equation}{PDEs}{Partial differential equations}
\abbr{PISD}{physics-informed spectral diffusion}{PISDs}{physics-informed spectral diffusion}
\abbr{DPS}{diffusion posterior sampling}{DPSs}{diffusion posterior sampling}
\abbr{SGD}{stochastic gradient descent}{SGDs}{stochastic gradient descent}
\abbr{GD}{gradient descent}{GDs}{gradient descent}
\abbr{PINN}{physics-informed neural network}{PINNs}{physics-informed neural networks}
\abbr{ODE}{ordinary differential equation}{ODEs}{ordinary differential equations}
\abbr{EDM}{elucidating diffusion models}{EDMs}{elucidating diffusion models}
\abbr{CFG}{classifier-free guidance}{CFGs}{classifier-free guidance}
\abbr{FAE}{functional autoencoder}{FAEs}{functional autoencoders}
\abbr{CViT}{continuous vision transformer}{CViTs}{continuous vision transformers}
\abbr{DiT}{diffusion transformer}{DiTs}{diffusion transformers}
\abbr{FDM}{foundation diffusion model}{FDMs}{foundation diffusion models}
\abbr*{EQUIP}{\textbf{EQU}ation-conditioned physics-\textbf{I}nformed latent diffusion for \textbf{P}DE families}{EQUIPs}{\textbf{EQU}ation-conditioned physics-\textbf{I}nformed latent diffusion for \textbf{P}DE families}
\abbr{AI}{artificial intelligence}{AIs}{artificial intelligences}

\hypersetup{				
	colorlinks,
	linkcolor={blue!50!black},
	citecolor={green!45!black},
	urlcolor={blue!50!black}
}
\theoremstyle{plain}

\theoremstyle{definition}

\theoremstyle{remark}

\usepackage{tcolorbox}
\tcbuselibrary{skins, listings}
\newcounter{algorithmcounter}  
\renewcommand{\thealgorithmcounter}{\arabic{algorithmcounter}}  %
\newtcolorbox[use counter=algorithmcounter]{myalgorithm}[3][]{
    enhanced,
    fonttitle=\bfseries,
    title=Algorithm~\thealgorithmcounter: #2,
    label={#3},  %
    label type=algorithmcounter,
    #1,
    colframe=black,
    colback=white,
    coltitle=black,
    colbacktitle=white,
    sharp corners,
    boxrule=0.5pt,
    boxsep=1mm,
    top=1mm,
    bottom=1mm,
    left=1mm,
    right=1mm
}

\crefname{algorithmcounter}{Algorithm}{Algorithms}
\Crefname{algorithmcounter}{Algorithm}{Algorithms}
\crefname{line}{line}{lines}
\Crefname{line}{Line}{Lines}

\newcommand{\paperTitle}{EQUIP: Towards a Diffusion Foundation Model\\ for PDEs under Partial Observations}

  \title{\paperTitle}
  \author[1,$\ast$]{Davide Gallon}
  \author[2,$\ast$]{Philippe von Wurstemberger}
  \affil[1]{Institute for Analysis and Numerics, University of M\"unster, Germany,\linebreak e-mail:~davide.gallon@uni-muenster.de}
  \affil[2]{School of Data Science, The Chinese University of Hong Kong, Shenzhen (CUHK-Shenzhen), China,\linebreak e-mail:~philippevw@cuhk.edu.cn}
  \affil[$\ast$]{Equal contribution}
  \date{}  %

\begin{document}

\maketitle

\begin{abstract}
Diffusion models can solve partial differential equation (PDE) problems in which only partial observations are available, but they are typically trained for one fixed equation.
We introduce EQUIP, a latent diffusion model which is trained on a whole class of PDEs and receives a symbolic representation of the equation as conditioning input.
To the best of our knowledge, EQUIP is the first generative model for PDEs whose conditioning input describes the equation itself, thus bringing the approach of equation-conditioned foundation models from operator learning to diffusion models.
EQUIP jointly generates PDE solutions and their input functions (e.g., source terms) and imposes the observations and the PDE at sampling time, so that the same model can be applied to forward and inverse problems without retraining.
We test a single EQUIP model on six families of linear and nonlinear stationary PDEs with sparse observations.
On the forward and inverse problems for these families EQUIP is more accurate than physics-informed neural networks, the only established method of comparable generality, in 10 of 12 cases and by a clear margin in all inverse problems.
In addition, on the Poisson and Helmholtz benchmarks it achieves lower errors in the inverse problem than all existing diffusion models from the literature which are trained specifically for one of these equations.
\end{abstract}

\section{Introduction}
\label{sec:intro}

\PDEs\ are a central tool to model phenomena in nature and in man-made systems \cite{evans2010partial,strauss2008partial} and the numerical approximation of their solutions is one of the main tasks of applied mathematics \cite{leveque2007finite,brenner2008mathematical,quarteroni2017numerical,trefethen2000spectral}.
Over the last decade many machine learning methods have been suggested for this task.
The advantages which such methods can have over classical approaches fall roughly into three categories:
(i) Some methods solve problems that classical solvers struggle with, for example, \PDEs\ in very high dimensions \cite{e2017deep,han2018solving} or problems in which the available data determine the solution only partially \cite{rozet2023score,huang2024diffusionpde},
(ii) some methods provide a single framework which can be applied with little adaptation to a wide range of \PDEs\ and \PDE\ problems, for example, \PINNs\ \cite{raissi2019physics,sirignano2018dgm,karniadakis2021physics}, and
(iii) some methods are much faster than classical solvers once they are trained, for example, neural operators \cite{lu2021deeponet,li2021fourier,kovachki2023neural}.

This article works towards a general purpose \PDE\ solver which receives a description of a \PDE\ and partial observations of the \PDE\ solution and its input functions (e.g., source terms, coefficient fields, or initial/boundary conditions) and generates a \PDE\ solution together with input functions that approximately satisfy the \PDE\ and are compatible with the observations.
Such a solver can be applied to a wide class of \PDE\ problems, including problems in which the observations determine the solution only partially, thus combining advantages (i) and (ii).
In particular, such a method can solve \emph{forward problems}, in which the input functions are observed and the solution is sought, \emph{inverse problems}, in which the solution is observed and an input function is sought, and \emph{sparse reconstruction problems}, in which only scattered values of some of these functions are known.

The most prominent methods which combine advantages (i) and (ii) in this sense are \PINNs\ \cite{raissi2019physics,sirignano2018dgm,karniadakis2021physics}.
In a \PINN\ the equation and the observations only enter through the loss function, so that the same method can be applied to essentially any \PDE\ and to any set of partial observations.
However, \PINNs\ have several disadvantages.
First, \PINNs\ can be hard to train and are known to be unreliable on some classes of problems \cite{krishnapriyan2021characterizing,wang2021understanding,wang2022when}.
Second, when a \PINN\ is applied to observations which do not determine the solution, there is no clear control over the prior.
Among all functions which are compatible with the equation and the observations, the function which is returned is selected by the inductive bias of the network architecture and the optimizer.
Third, a \PINN\ is trained from scratch for every new \PDE\ problem and nothing is carried over from one problem to the next, which can make \PINNs\ slow.

Recently, diffusion models have been introduced as approaches for \PDE\ problems with partial observations \cite{rozet2023score,shu2023physics,du2024conditional,huang2024diffusionpde}.
The approach of DiffusionPDE \cite{huang2024diffusionpde} and its follow-ups (cf., e.g., \cite{yao2025guided,gallon2026physics,li2026dibilps,sawhney2025prisma} and \cref{sec:related} for further references) is to train a diffusion model to generate a \PDE\ solution together with its input functions.
In this way the model learns a prior over solutions and input functions from data.
Once such a model is trained, it can be used without retraining for different \PDE\ problems (forward, inverse, and sparse reconstruction problems) by imposing the available observations during the generation process.
If the observations do not determine the solution, then the model generates a solution which is compatible with the observations and plausible under the learned prior. 
However, all diffusion models of this kind which we are aware of are trained for one fixed equation and vary the \PDE\ problem through the imposed observations (see \cref{sec:related} for a detailed discussion).

\begin{figure*}[t]
    \centering
    \includegraphics[width=\textwidth]{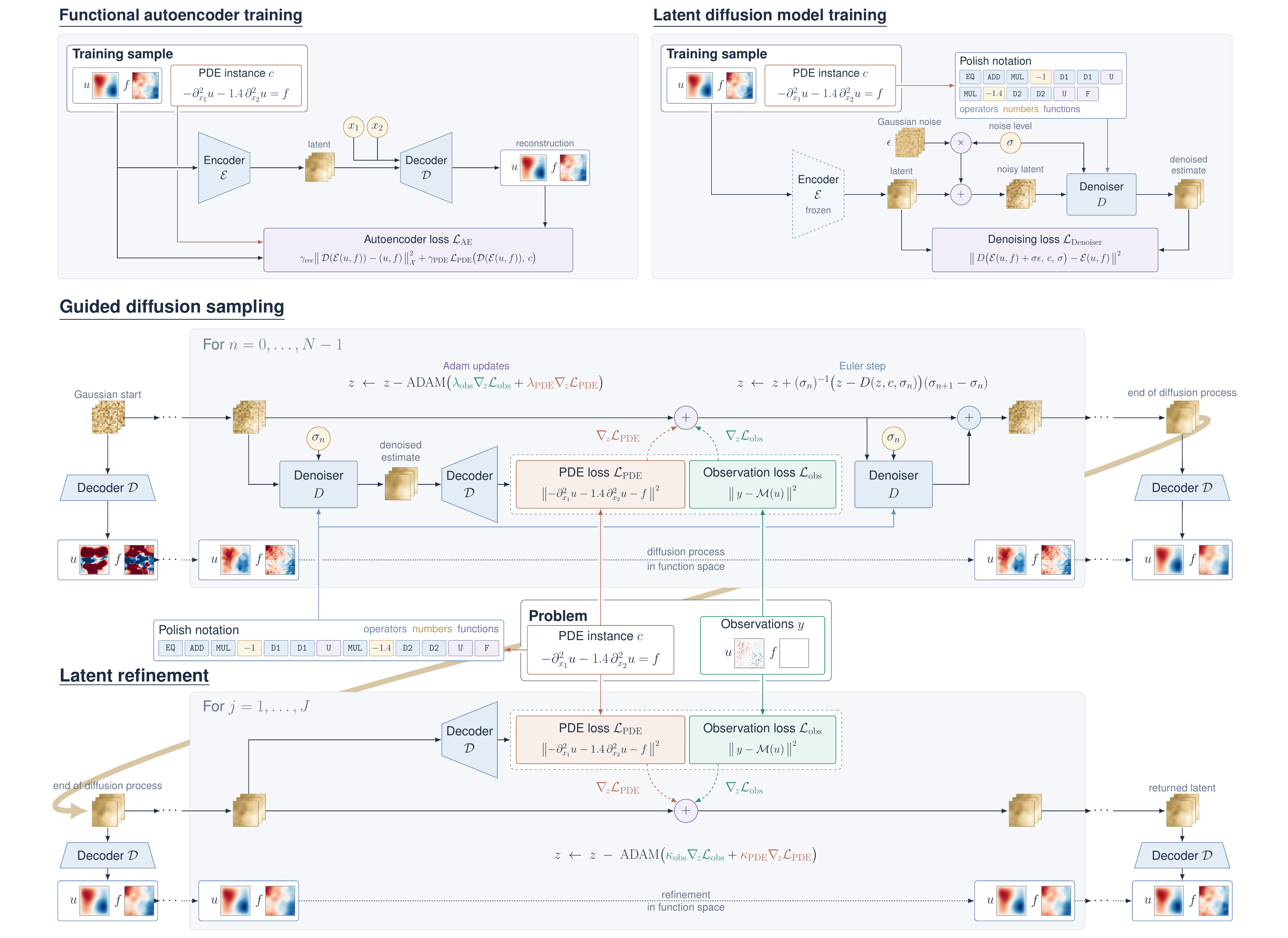}
    \caption{Training and inference of \EQUIP{}.
    }
    \label{fig:equip-scheme}
\end{figure*}

In this work we introduce \EQUIP{}, a conditional latent diffusion model which is trained on solutions of a whole class of \PDEs\ and with a denoiser which receives a symbolic representation of the equation as conditioning input.
Once our model is trained, it can be applied to forward, inverse, and sparse reconstruction problems for every \PDE\ of this class without retraining.
\EQUIP{} is illustrated in \cref{fig:equip-scheme}.
To the best of our knowledge, \EQUIP{} is the first generative model for \PDEs\ whose conditioning input describes the equation itself, thus bringing the idea of equation-conditioned neural operators such as PROSE \cite{liu2024prose} to diffusion models.
Existing generative models which are trained on several equations or on one equation with varying parameters either receive only a label for the type of the equation \cite{holzschuh2025pdetransformer,mollaali2026padam}, receive the values of a few physical parameters of one fixed equation \cite{kohl2024benchmarking,gao2024generative,zhou2024text2pde,koupai2025efficient,li2026generative,rozet2025lost,roy2026amortized,baldan2026physics}, or have to infer the equation from data \cite{chen2026latent,serrano2025zebra,koupai2025enma}.
We discuss these works in detail in \cref{sec:related}.

We test a single \EQUIP{} model on forward and inverse problems with sparse observations for six families of linear and nonlinear stationary \PDEs, which include the Poisson and Helmholtz equations (see \cref{sec:experiments}).
In the more difficult inverse problem \EQUIP{} is clearly more accurate in all six families than \PINNs\ which are trained separately for every test problem.
Moreover, on the Poisson and Helmholtz benchmarks for diffusion models for \PDEs\ (cf., e.g., \cite{huang2024diffusionpde,yao2025guided,gallon2026physics}) \EQUIP{} achieves errors below $10\%$ in the inverse problem, whereas the lowest errors which have been reported for diffusion models trained for one of the two equations are, to the best of our knowledge, above $12\%$.

\section{Related work}
\label{sec:related}

\subsection{Diffusion models for PDEs}
\label{sec:related-applications}

In this section we discuss the applications of diffusion models to \PDEs\ in the literature and the mechanisms on which they are based.

\subsubsection{Applications}
\label{sec:related-applications-diffusion}

Diffusion models have been applied to \PDEs\ in three main ways.
Firstly, diffusion models are used for the type of problem considered in this article: the generation of solutions of \PDEs\ from partial observations (cf., e.g., \cite{shu2023physics,rozet2023score,jacobsen2025cocogen,du2024conditional,li2024learning,huang2024diffusionpde,gao2024generative,shysheya2024conditional,cheng2025gradient,andry2025appa,yao2025guided,li2025videopde,utkarsh2025physics,Wang2025,ji2026geofunflow,koupai2025efficient,sawhney2025prisma,lin2026decoupled,chang2026stabilizing,gallon2026physics,mollaali2026padam,li2026dibilps}).
Such models are applied to inverse problems, data assimilation, and sparse reconstruction problems.
Secondly, diffusion models are used as surrogates for the time evolution of a system, that is, they generate the next state or the next few states from the previous states and are applied autoregressively (cf., e.g., \cite{kohl2024benchmarking,serrano2024aroma,li2026generative,holzschuh2025pdetransformer,koupai2025enma,rozet2025lost,chen2026latent}).
The main motivation for such generative surrogates is that deterministic surrogates become unstable or overly smooth in long rollouts (cf., e.g., \cite{kohl2024benchmarking,molinaro2026generative}).
Thirdly, diffusion models are used to generate states or entire trajectories of a system from a complete description of the problem, for example, from physical parameters, an initial state, or a text prompt (cf., e.g., \cite{bastek2025physics,molinaro2026generative,zhou2024text2pde,baldan2026physics,nikken2026latent,roy2026amortized}).
The aim of such approaches is typically to sample the statistics of a system, for example, of a turbulent flow, at a low cost.

\subsubsection{Conditioning mechanisms for partial observations}
\label{sec:related-partial}

\EQUIP{} is a diffusion model of the first type described in \cref{sec:related-applications-diffusion}, that is, it generates solutions of \PDEs\ conditioned on partial observations.
In this section we discuss the mechanisms by which such conditioning is done in the literature.
We sort them into three groups according to how the observations enter the generation process.
\EQUIP{} belongs to the first of these groups and imposes the observations through gradient-based guidance at sampling time, with several Adam updates on the guidance loss in every diffusion step (see \cref{sec:method}).

\paragraph{Gradient-based guidance at sampling time.}
Many models impose the observations only at sampling time through the gradient of an observation loss.
This mechanism goes back to \DPS\ \cite{chung2023diffusion}, which was introduced for inverse problems in imaging and which evaluates the observation loss on the denoised estimate of the current sample.
Score-based data assimilation \cite{rozet2023score} builds on \DPS\ with a modified likelihood term for trajectories of dynamical systems and Appa \cite{andry2025appa} applied this approach in a latent space to trajectories of the state of the global atmosphere.
CoNFiLD \cite{du2024conditional} adapts \DPS\ to a latent diffusion model for turbulent flows in order to impose sparse sensor measurements.
Following \DPS, DiffusionPDE \cite{huang2024diffusionpde} guides the sampling process with an observation loss and a \PDE\ residual.
Several follow-ups of DiffusionPDE keep this guidance and change the space in which the diffusion model lives.
FunDPS \cite{yao2025guided} formulates the diffusion model and the guidance in function space and PISD \cite{gallon2026physics} works in a latent space of scaled spectral coefficients.
S3GM \cite{li2024learning}, the latent diffusion model in \cite{gao2024generative}, and pADAM \cite{mollaali2026padam} also belong to this group and are discussed in \cref{sec:related-several} below.

\paragraph{Observations as an input of the denoiser.}
Other models give the observations to the denoiser as an additional input, so that the denoiser is trained on pairs of observations and solutions.
VideoPDE \cite{li2025videopde} treats every \PDE\ problem as an inpainting problem and gives the observed values and their positions to the denoiser.
PRISMA \cite{sawhney2025prisma} trains the denoiser with randomly chosen sets of observed values.
In CoCoGen \cite{jacobsen2025cocogen} sparse sensor measurements are the input of an additional conditioning network.
FunDiff \cite{Wang2025} and GeoFunFlow \cite{ji2026geofunflow} encode a coarse or partial observation of a function and give this encoding to a flow matching model in a latent space.

\paragraph{Combinations and other approaches.}
The two ways of conditioning on observations above are compared in \cite{shysheya2024conditional}, where it is recommended to combine them.
Di-BiLPS \cite{li2026dibilps} is such a combination, in which the denoiser of a latent diffusion model receives an embedding of the sparse observations and the sampling process is in addition guided with an observation loss and a \PDE\ residual.
In \cite{shu2023physics} the observations enter through the starting point of the sampling process, that is, a sparse or low resolution flow field is interpolated to the grid, noise is added, and the diffusion model denoises the result.
A further group of works replaces the gradient of a loss by correction or projection steps.
ECI sampling \cite{cheng2025gradient} and PCFM \cite{utkarsh2025physics} modify every sampling step of a flow matching model such that constraints such as initial conditions, boundary conditions, or conservation laws hold exactly on the generated functions.
In DDIS \cite{lin2026decoupled} the diffusion model only learns the distribution of the input function and the observations are imposed by Langevin steps through a separately trained neural operator.

\subsubsection{Representation of functions}
\label{sec:related-functions}

The objects which a diffusion model for \PDEs\ has to generate are functions.
Standard diffusion models, however, generate vectors in finite-dimensional spaces.
In this section we discuss how this gap is bridged in the literature.

A standard approach is to work directly with the values of the functions on a fixed grid, as DiffusionPDE, S3GM \cite{li2024learning}, VideoPDE \cite{li2025videopde}, PDE-Transformer \cite{holzschuh2025pdetransformer}, and pADAM \cite{mollaali2026padam} do.
In the limit of infinite grid resolution, however, the independent Gaussian noise at the grid points of such a diffusion model becomes spatial white noise, which is not a function, and consequently the diffusion process is ill-defined in function space (cf., e.g., \cite{kerrigan2023diffusion,lim2025score,pidstrigach2024infinite}).
A second approach is therefore to define the diffusion process directly in an infinite-dimensional function space \cite{kerrigan2023diffusion,lim2025score,kerrigan2024functional}, which is the approach of FunDPS \cite{yao2025guided} and of the functional flow matching models used in \cite{cheng2025gradient,utkarsh2025physics}.

A third approach is to train the diffusion model in a finite-dimensional latent space as in latent diffusion models \cite{rombach2022high}.
PISD \cite{gallon2026physics} uses a latent space of scaled spectral coefficients which does not have to be learned.
In most other works the latent space is learned by an autoencoder and these works differ in what the decoder returns.
In \cite{gao2024generative,andry2025appa,rozet2025lost,nikken2026latent} the autoencoder is trained on a fixed discretization of the functions, so that the generated functions are again only available on a grid or mesh.
In \cite{zhou2024text2pde,li2026generative,koupai2025efficient,li2026dibilps} the decoder maps a latent grid to arbitrary query points with a learned local kernel.
This allows the generated functions to be evaluated at arbitrary points, but these decoders are designed to change the mesh or the resolution and not to be differentiated with respect to the query point.
In particular, none of these works differentiates the decoder with respect to the query point in order to obtain the derivatives which are needed for a physics-informed loss or guidance.
Finally, in \cite{du2024conditional,serrano2024aroma,Wang2025,ji2026geofunflow} the decoder is itself a neural network which receives a query point as an input, so that every latent variable is decoded to a function which can be evaluated and differentiated at arbitrary points.
Such autoencoders are referred to as \FAEs\ (cf., e.g., \cite{bunker2025autoencoders}) and \EQUIP{} is based on a \FAE\ as well.
The architecture of our \FAE\ is partially inspired by FunDiff \cite{Wang2025} and its decoder is based on the \CViT\ \cite{wang2025cvit} (see \cref{sec:method-architectures}).

\subsubsection{Physics-informed approaches}
\label{sec:related-physics}

The generation of \PDE\ solutions by diffusion models naturally lends itself to the inclusion of the \PDE\ residual and different ways to include it have been proposed in the literature.
We sort them into three groups according to where the residual enters the method.

\paragraph{PDE residual in a training loss.}
Some models use the \PDE\ residual as part of the training objective of the generative network.
PIDM \cite{bastek2025physics} adds the \PDE\ residual to the denoising loss of a diffusion model, PBFM \cite{baldan2026physics} adds it to the flow matching loss, and in \cite{chang2026stabilizing} it is added to the training loss of a consistency model.
While improving the physical consistency of the generated samples, such approaches trade this against the accuracy of the learned distribution (see \cite{baldan2026physics}).
FunDiff \cite{Wang2025} includes the residual in the training loss of its autoencoder, as does \EQUIP{}.

\paragraph{PDE residual as an input of the denoiser.}
A few approaches employ the \PDE\ residual as an additional input to the denoiser.
In PRISMA \cite{sawhney2025prisma} this input is the residual of the current noisy sample on the diffusion trajectory and in \cite{shu2023physics} it is the gradient of this residual.

\paragraph{PDE residual guidance at sampling time.}
Most commonly the residual enters at sampling time as a guidance or correction term.
This is the case in DiffusionPDE \cite{huang2024diffusionpde}, FunDPS \cite{yao2025guided}, CoCoGen \cite{jacobsen2025cocogen}, and Di-BiLPS \cite{li2026dibilps}, all of which approximate the derivatives in the residual by finite differences on a grid.
DiffusionPDE and FunDPS add the gradient of the \PDE\ residual to the observation guidance of \DPS\ (cf.\ \cref{sec:related-partial}), CoCoGen appends a gradient step on the residual to the steps of its sampler, and Di-BiLPS guides a latent diffusion model with the residual of the decoded function.
CoCoGen evaluates the residual on the current noisy sample, whose derivatives are ill-defined in the limit of infinite grid resolution, since the noise becomes white noise in this limit (cf.\ \cref{sec:related-functions}) and DiffusionPDE and FunDPS evaluate the residual on the denoised estimate of the current sample, which is unreliable at high noise levels.
Consequently, these three methods only use the residual in the last part of the sampling process.

PISD \cite{gallon2026physics} computes the derivatives exactly in its latent space of scaled spectral coefficients, in which the generated functions remain regular, and can thus use the residual during the entire sampling process.
Similarly, in \EQUIP{} the residual is computed exactly, by automatic differentiation of the decoder of the \FAE\ with respect to its input variables (cf.\ \cref{sec:related-functions}).
Since the decoded functions are regular, we can use the residual during the entire sampling process and in a subsequent \PINN-style fine-tuning of the generated function (see \cref{sec:method}).
To the best of our knowledge, \EQUIP{} is the only diffusion model in which the \PDE\ residual is computed by automatic differentiation of the decoder at inference time.

\subsubsection{Generative models trained on several equations}
\label{sec:related-several}

We consider it one of the main contributions of \EQUIP{} that it receives a full symbolic representation of the \PDE\ as conditioning input and can therefore be applied to a wide class of \PDEs\ (see \cref{sec:method}).
There already exist generative models which are trained on data from more than one equation or on one equation with varying parameters.
In order to differentiate \EQUIP{} from these models, we discuss them in this section and sort them into three groups according to the information about the equation which they receive.
Many of these models are autoregressive surrogates in the sense of \cref{sec:related-applications-diffusion} and thus do not generate the entire \PDE\ solution at once as \EQUIP{} does.

\paragraph{No information about the equation.}
Some models receive no information about the equation.
LGS \cite{chen2026latent} is trained on 12 families of \PDEs\ and predicts the next state with a flow matching model in a latent space, so that the equation has to be inferred from the previous states.
Zebra \cite{serrano2025zebra} is an autoregressive transformer which predicts discrete tokens of the next states.
Its successor ENMA \cite{koupai2025enma} works with continuous tokens instead.
The time stepping is again done by a transformer and a small flow matching model is only used to sample the individual tokens.
In both Zebra and ENMA the equation is specified implicitly through example trajectories of the same equation or through the first states of the trajectory.
S3GM \cite{li2024learning} is trained on solutions of one dynamical system in which physical parameters such as the Reynolds number vary.
These parameters are not given to the model but are generated together with the solution, so that they can be inferred from partial observations (cf.\ \cref{sec:related-partial}).

\paragraph{A label for the equation.}
Two models receive a label for the equation.
PDE-Transformer \cite{holzschuh2025pdetransformer} is a flow matching model which predicts the next state on a grid and is trained on 16 types of \PDEs.
It receives a label for the type of the equation, whereas the parameters which vary within a type are not given to the model, and it does not consider \PDE\ problems with partial observations.
pADAM \cite{mollaali2026padam} is a diffusion model for \PDE\ problems with partial observations (cf.\ \cref{sec:related-partial}) whose denoiser receives a class label which distinguishes up to six \PDEs.
Similarly to S3GM, the coefficients of the equation are not given to the model but are generated together with the solution.
Moreover, pADAM does not generate the entire solution but an initial state and a final state of the solution on a grid together with up to three coefficients of the equation.

\paragraph{Physical parameters of one equation.}
The remaining models receive the values of one or a few physical parameters of one fixed equation.
An early example is ACDM \cite{kohl2024benchmarking}, an autoregressive diffusion model which receives the Reynolds number or the Mach number of a flow.
The Reynolds number is also an input of the flow matching model for Kolmogorov flows in \cite{baldan2026physics} and of the latent diffusion model in \cite{gao2024generative}.
The latter generates sequences of flow states on a fixed mesh for one flow configuration and is also used to reconstruct a flow from measurements at some of the mesh points (cf.\ \cref{sec:related-partial}).
In \cite{roy2026amortized} a diffusion model which generates states of the Kuramoto--Sivashinsky equation receives the viscosity parameter of the equation.
The autoregressive latent models in \cite{li2026generative} and \cite{rozet2025lost} receive a few parameters of the simulated system.
ECHO \cite{koupai2025efficient}, which completes trajectories in a latent space from observed states, optionally receives \PDE\ parameters such as a viscosity.
Text2PDE \cite{zhou2024text2pde} generates entire trajectories in a latent space and is conditioned on the first state or on a text prompt.
This prompt does not describe the equation but the setup of one fixed equation, for example, the position of an obstacle, the inlet velocity, and the Reynolds number, and a separate model is trained for every data set.
We also mention DDP-ROM \cite{nikken2026latent}, a latent diffusion model for a flow around an obstacle whose denoiser receives two parameters of the inflow through \CFG.
Since these parameters are boundary data and do not change the equation, we include this model here only because of its conditioning mechanism.

\paragraph{Comparison with EQUIP.}
In all of these models the conditioning input, if there is one, selects one equation from a fixed list or changes the regime of one fixed equation.
In particular, all of the models in \cref{sec:related-partial} which generate entire solutions of \PDEs\ from partial observations are trained for one fixed equation, in some cases with varying physical parameters of this equation, and none of them receives a description of the equation which should be solved.
In contrast, the conditioning input of \EQUIP{} is a description of the equation itself, that is, of its terms and its coefficients.
The class of equations which one model covers is therefore not a list but consists of all equations which can be written with these terms.
To the best of our knowledge, \EQUIP{} is the first generative model for \PDEs\ whose conditioning input describes the equation itself.

\subsection{Equation-conditioned neural operators}
\label{sec:related-operators}

The idea of giving the equation to a model as an input, which \EQUIP{} uses for a generative model, was developed for neural operators.
Neural operators \cite{lu2021deeponet,li2021fourier,kovachki2023neural} learn the solution operator of one fixed \PDE, that is, the mapping from the input functions to the solution.
Several works extend this approach to models which are trained on many different \PDEs\ and which receive the equation as an additional input.
Such models are often referred to as foundation models for \PDEs\ and can be seen as the deterministic counterpart of \EQUIP{}.
Once they are trained, they return the solution in a single forward pass and are therefore much faster than \EQUIP{}, which requires a generation process for every \PDE\ problem.
We do not aim to compete with these models on speed, which is advantage (iii) in the introduction.
On the other hand, these models are less flexible, since they return a single solution and require that the input functions are known completely.
They are therefore not designed for problems in which the observations determine the solution only partially.
In this section we discuss how the equation is given to these models.

PDEformer \cite{ye2024pdeformer,ye2025pdeformer} represents the equation as a computational graph.
PITT \cite{lorsung2024pitt}, PROSE \cite{liu2024prose,sun2024prosepde,liu2024prosefd}, and PI-MFM \cite{zhu2025pi} represent the equation as a sequence of symbolic tokens.
Unisolver \cite{zhou2025unisolver} and UPS \cite{shen2024ups} embed a text description of the equation with a language model.
The equation-aware neural operators in \cite{zhu2025equationaware} use the vector of coefficients of a fixed dictionary of terms.
In ICON \cite{yang2023incontext,Yang2024} the equation is specified implicitly through examples of input functions and corresponding solutions.
The symbolic representation of the equation in Polish notation which we use in \EQUIP{} is inspired by PROSE \cite{liu2024prose} (see \cref{sec:method-architectures}).

\section{Method}
\label{sec:method}

We now formally describe \EQUIP\ in an abstract setting. 

\subsection{Problem setup}

\newcommand{\Functionspace}{\mathcal{X}}
\newcommand{\Domain}{\Omega}
\newcommand{\PDEstructure}{\mathcal{C}}
\newcommand{\PDEloss}{\mathcal{L}_{\text{PDE}}}
\newcommand{\Auxiliaryloss}{\mathcal{L}_{\text{aux}}}
\newcommand{\PDEdistribution}{\nu}
\newcommand{\latentVar}{z}         %
\newcommand{\noiseLevel}{\sigma}   %
\newcommand{\noiseVar}{\epsilon}   %
\newcommand{\rvFunction}{x}        %
\newcommand{\rvPDE}{c}
\newcommand{\dataFunction}{x}      %
\newcommand{\dataPDE}{c}
\newcommand{\Functioninstance}{x}  %
\newcommand{\PDEinstance}{c}       %
\newcommand{\nrData}{M}            %
\newcommand{\nrAdamSteps}{K}       %
\newcommand{\adamIndex}{k}         %

\newcommand{\Torus}{\mathbb{T}}

We consider a class of \PDEs\ specified by a residual functional $\PDEloss \colon \Functionspace \times \PDEstructure \to [0, \infty)$, where $\PDEstructure$ is a set of symbolic representations of \PDE\ instances of this class and $\Functionspace$ is a Hilbert space of tuples of functions consisting of a \PDE\ solution and its input functions (e.g., source terms, coefficient fields, or initial/boundary conditions).
We assume access to training data $(\dataFunction, \dataPDE) \in \Functionspace \times \PDEstructure$, where $\dataPDE$ represents a \PDE\ instance and $\dataFunction$ is a solution tuple of this \PDE\ instance in the sense that $\PDEloss(\dataFunction, \dataPDE) = 0$.
Such data can be (approximately) generated, for example, with classical \PDE\ solvers.
We write $\PDEdistribution \colon \Borel(\Functionspace \times \PDEstructure) \to [0,1]$ for the distribution of the training data.

\subsection{Function autoencoding}
\newcommand{\encoder}{\mathcal{E}}
\newcommand{\decoder}{\mathcal{D}}
\newcommand{\encoderTrainableParameters}{\mathfrak{d}_{\encoder}}
\newcommand{\decoderTrainableParameters}{\mathfrak{d}_{\decoder}}
\newcommand{\latentDim}{l}
\newcommand{\encoderOptimalParameters}{\theta^\ast_{\encoder}}
\newcommand{\decoderOptimalParameters}{\theta^\ast_{\decoder}}
\newcommand{\autoencoderLoss}{\mathcal{L}_{\text{AE}}}
\newcommand{\AEweightRec}{\gamma_{\mathrm{rec}}}   %
\newcommand{\AEweightPDE}{\gamma_{\mathrm{PDE}}}   %

We first train a \FAE\ (cf.\ \cite{bunker2025autoencoders}) to represent solution tuples in $\Functionspace$ by latent variables in $\R^{\latentDim}$.
The encoder $\encoder \colon \Functionspace \to \R^{\latentDim}$ maps solution tuples to latent variables, the decoder $\decoder \colon \R^{\latentDim} \to \Functionspace$ maps latent variables back to tuples of functions, and both are trained jointly to minimize
\begin{equation}
\label{eq:ae-loss}
\begin{split} 
    \autoencoderLoss(\encoder, \decoder) 
=
    \mathbb E_{(\rvFunction,\rvPDE) \sim \PDEdistribution} 
        \big[\AEweightRec\norm*{
        \decoder(\encoder(\rvFunction)) - \rvFunction
        }_\Functionspace^2+
        \AEweightPDE\PDEloss\pr*{\decoder(\encoder(\rvFunction)), \rvPDE}\big],
\end{split}
\end{equation}
where the weights $\AEweightRec, \AEweightPDE \in [0,\infty)$ are hyperparameters.
This objective combines the standard reconstruction error with a physics-informed residual penalty induced by $\PDEloss$.
The space $\Functionspace$ is typically a Sobolev space, so that the reconstruction error also measures errors in the derivatives.
In practice we choose the decoder as a neural network which receives a latent variable and a query point, so that the derivatives in the Sobolev norm and in $\PDEloss$ can be computed by automatic differentiation (see \cref{sec:method-architectures}).

\subsection{Equation-conditioned latent diffusion}
\label{sec:dm}

\newcommand{\denoiser}{D}   %
\newcommand{\optimalDenoiserParameters}{\theta^\ast_{\denoiser}}
\newcommand{\denoiserTrainableParameters}{\mathfrak{d}_{\denoiser}}
\newcommand{\dropoutProbability}{p}
\newcommand{\Bernoulli}{\text{Ber}}
\newcommand{\sigmaMax}{\noiseLevel_{\text{max}}}
\newcommand{\LogNormal}{\mathrm{Lognormal}}
\newcommand{\pMean}{P_{\text{mean}}}
\newcommand{\pStd}{P_{\text{std}}}
\newcommand{\denoiserLoss}{\mathcal{L}_{\text{Denoiser}}}
\newcommand{\dropOutVariable}{\mathbf{d}}
\newcommand{\guidanceTemperature}{w}
\newcommand{\noiseSchedule}{\noiseLevel}
\newcommand{\noiseDistribution}{\mu}   %
\newcommand{\latentProcess}{\latentVar}

We then train a conditional diffusion model on the latent variables of the training data following the \EDM\ framework of \cite{Karras2022}.
Its denoiser $\denoiser \colon \R^{\latentDim} \times \PDEstructure  \times (0, \infty) \to \R^{\latentDim}$ receives a noisy latent variable, a \PDE\ instance, and a noise level and is trained to minimize
\begin{equation}
\label{eq:denoiser-loss}
\begin{split}
&\denoiserLoss(\denoiser)=
\mathbb{E}_{(\rvFunction,\rvPDE,\noiseLevel,\noiseVar)\sim\PDEdistribution\otimes\noiseDistribution\otimes\mathcal{N}(0,\idMatrix{\latentDim})}\Big[
    \norm*{
        \denoiser(
            \encoder(\rvFunction)+\noiseLevel\noiseVar,\rvPDE,\noiseLevel)
        -\encoder(\rvFunction)
    }^2
\Big],
\end{split}
\end{equation}
where $\noiseDistribution \colon \Borel((0,\infty)) \to [0,1]$ is the distribution of the training noise levels.

The trained denoiser can be used to generate solution tuples of a given \PDE\ instance without any observations.
For a \PDE\ instance $\PDEinstance \in \PDEstructure$, we fix a noise schedule $\noiseSchedule\colon[0,T]\to[0,\infty)$
 and integrate the probability-flow \ODE\
\begin{equation}
\label{dm:eq1}
\begin{split} 
    \mathrm{d} \latentProcess_t 
 &=
    -\dot{\noiseLevel_t}(\noiseLevel_t)^{-1}
    \br[\Big]{
       \denoiser(\latentProcess_t, \PDEinstance, \noiseLevel_t)
        - 
        \latentProcess_t
    }
    \mathrm{d} t,
\quad 
    t \in (0,T],
\end{split}
\end{equation}
backward in time from $\latentProcess_{T} \sim \mathcal{N}(0, \noiseLevel_T^2 \idMatrix{\latentDim})$.
With all components chosen appropriately, $\decoder(\latentProcess_0)$ is then approximately distributed like the solution tuples of $\PDEinstance$ in the training data and, in particular, $\PDEloss(\decoder(\latentProcess_0), \PDEinstance) \approx 0$.

\subsection{Sampling conditioned on partial observations}
\label{sec:approxPDE}

\newcommand{\measurementOperator}{\mathcal{M}}
\newcommand{\measurement}{y}
\newcommand{\measurementGuidance}{\lambda_{\mathrm{obs}}}
\newcommand{\pdeGuidance}{\lambda_{\mathrm{PDE}}}
\newcommand{\measurementDim}{m}

\newcommand{\SGDlatent}{Z}
\newcommand{\SGDdenoiser}{\Theta}
 
\newcommand{\LRPDE}{\kappa_{\mathrm{PDE}}}          %
\newcommand{\LRMeasurement}{\kappa_{\mathrm{obs}}}  %
\newcommand{\gradObs}{G_{\mathrm{obs}}}   %
\newcommand{\gradPDE}{G_{\mathrm{PDE}}}   %

The main goal of \EQUIP\ is to sample solution tuples of \PDEs\ conditioned on partial observations.
Specifically, given an observation operator $\measurementOperator \colon \Functionspace \to \R^{\measurementDim}$, observations $\measurement \in \R^{\measurementDim}$, and a \PDE\ instance $\PDEinstance \in \PDEstructure$, we seek a tuple $\Functioninstance \in \Functionspace$ which satisfies both the observations and the \PDE, that is,
\begin{equation}
\label{approxPDE:eq1}
\begin{split} 
    \measurementOperator(\Functioninstance) = \measurement
    \qandq
    \PDEloss(\Functioninstance, \PDEinstance) = 0.
\end{split}
\end{equation}
If \cref{approxPDE:eq1} does not determine $\Functioninstance$, the sampled tuple should in addition be plausible under the distribution learned in \cref{sec:dm}.

\newcommand{\inverseLatentProcess}{\latentVar}
\newcommand{\nrTimeDiscr}{N}
\newcommand{\ADAM}{\operatorname{ADAM}}
\newcommand{\nrPINNsSteps}{J}          %
\newcommand{\refinementIndex}{j}       %
\newcommand{\PINNsprocess}{Y}
\newcommand{\decoderPINNs}{\Theta}

To enforce both constraints during sampling we build on the guidance mechanism of PISD \cite{gallon2026physics}, which evaluates an observation loss and the \PDE\ residual on the decoded denoised estimate as in \DPS\ \cite{chung2023diffusion} and replaces the gradient steps of \DPS\ by Adam updates (cf.\ AdamDPS \cite{belardi2026adaptive}), and extend it to several Adam updates per diffusion step.
Concretely, we discretize the \ODE\ \cref{dm:eq1} with the Euler method and perform several Adam updates on a weighted combination of the two losses before every Euler step.
In addition, after the last Euler step we further refine the latent sample with Adam updates on the same two losses, now evaluated directly on the decoded latent sample.
We summarize the resulting sampling procedure in \cref{sampling} and refer to \cref{fig:equip-scheme} for an illustration of the training and of the sampling of \EQUIP.
In \cref{sampling}, $\ADAM$ denotes the Adam optimizer \cite{kingma2015adam}, which keeps its state between diffusion steps and is reset before the latent refinement.
\begin{myalgorithm}{\EQUIP\ sampling}{sampling}
\small
\begin{algorithmic}[1]

\Statex\vspace{-2mm}
\Statex\textbf{\underline{Guided diffusion sampling}}
\Statex \vspace{-2mm}
    \Statex\textbf{Require:}
    \# diff.\ steps $\nrTimeDiscr \in \N$, \# Adam updates (per diff.\ step) $\nrAdamSteps\in \N$,
    noise levels $\noiseLevel_0 > \noiseLevel_1 > \ldots > \noiseLevel_{\nrTimeDiscr} \geq 0$,
    parameters $\measurementGuidance, \pdeGuidance \in [0, \infty)$

\State $\latentVar\sim\mathcal N(0,\noiseLevel_0^2 \idMatrix{\latentDim})$

\For{$n=0$ to $\nrTimeDiscr-1$}
    \For{$\adamIndex=1$ to $\nrAdamSteps$}
        \State
        $\gradObs \gets
        \nabla_{\latentVar}
        \br[\big]{\norm{
            \measurement - \measurementOperator(\decoder(\denoiser(\latentVar,\PDEinstance,\noiseLevel_n)))
        }^2}$
        \State
        $\gradPDE \gets
        \nabla_{\latentVar}
        \br[\big]{
            \PDEloss\pr*{
                \decoder(\denoiser(\latentVar,\PDEinstance,\noiseLevel_n)),
                \PDEinstance
            }
        }
        $
        \State $\latentVar\gets \latentVar-\ADAM(\measurementGuidance \gradObs + \pdeGuidance \gradPDE)$
    \EndFor
    \State $\latentVar\gets \latentVar+(\noiseLevel_n)^{-1}(\latentVar-\denoiser(\latentVar,\PDEinstance,\noiseLevel_n))(\noiseLevel_{n+1}-\noiseLevel_n)$
\EndFor

\Statex \vspace{-2mm}
\Statex\textbf{\underline{Latent refinement}}
\Statex \vspace{-2mm}
    \Statex\textbf{Require:}
    \# refinement steps $\nrPINNsSteps \in \N$,
    parameters $\LRMeasurement, \LRPDE \in [0, \infty)$

\For{$\refinementIndex=1$ to $\nrPINNsSteps$}
    \State
        $\gradObs \gets
        \nabla_{\latentVar}
        \br[\big]{\norm{
            \measurement - \measurementOperator(\decoder( \latentVar))
        }^2}$
    \State
        $\gradPDE \gets
        \nabla_{\latentVar}
        \br[\big]{
            \PDEloss\pr*{
                \decoder( \latentVar),
                \PDEinstance
            }
        }
        $
    \State $\latentVar\gets \latentVar-\ADAM(\LRMeasurement \gradObs + \LRPDE \gradPDE)$
\EndFor

\State \textbf{Return} $\decoder(\latentVar)$

\end{algorithmic} 
\end{myalgorithm}

\subsection{Model components}
\label{sec:method-architectures}

In this section we specify the symbolic representation of the \PDE\ instances and the architectures which we use in \EQUIP{} (see \cref{app:architecture} for all hyperparameters).

\paragraph{Symbolic representation of the PDE instances.}
We represent a \PDE\ instance as a sequence of symbols in Polish notation as in PROSE \cite{liu2024prose} (see \cref{fig:equip-scheme} for an example).
In this notation an equation is written as a sequence of three kinds of symbols: operators (equality, addition, multiplication, powers, and partial derivatives), the functions of the solution tuple, and numbers, which carry the values of the coefficients and of the exponents.

\paragraph{Functional autoencoder.}
The architecture of the \FAE\ has to be chosen according to the functions which make up the solution tuples. Our choices are inspired by FunDiff \cite{Wang2025}.
As encoder we use a vision transformer \cite{dosovitskiy2021image} which receives the values of the \PDE\ solution and the input functions on a grid and returns a latent variable in the form of a grid of tokens.
For the decoder we follow the \CViT\ \cite{wang2025cvit} in which the coordinates of a query point are combined with the latent grid of tokens through cross-attention to produce function values at this query point.
The derivatives of the decoded functions can thus be computed by automatic differentiation of the decoder with respect to the query point.

\paragraph{Denoiser.}
As denoiser we use a \DiT\ \cite{peebles2023scalable} which acts on the latent grid of tokens.
The denoiser takes both the \PDE\ instance in Polish notation and the noise level as conditioning inputs.
The Polish encoding is mapped to a vector by a transformer and the noise level is mapped to a vector of the same size by a small neural network.
The two vectors are then added and their sum enters every block of the \DiT\ through adaptive layer normalization.

\section{Experiments}
\label{sec:experiments}

In this section we test \EQUIP{} on forward and inverse problems with sparse observations for six families of stationary \PDEs, where a single model is trained for all six families.
Our implementation is available at \url{https://github.com/davidegallon/EQUIP}.

\subsection{PDE families and tasks}
\label{sec:exp-pdes}
\newcommand{\reactionCoef}{r}   %
\newcommand{\coordOne}{x_1}   %
\newcommand{\coordTwo}{x_2}   %
\newcommand{\dOne}{\partial_{\coordOne}}      %
\newcommand{\dTwo}{\partial_{\coordTwo}}
\newcommand{\ddOne}{\partial_{\coordOne}^2}
\newcommand{\ddTwo}{\partial_{\coordTwo}^2}
\newcommand{\diffOne}{a_1}    %
\newcommand{\diffTwo}{a_2}
\newcommand{\advOne}{b_1}     %
\newcommand{\advTwo}{b_2}
\newcommand{\quadDistr}{\mathcal{Q}}   %

We consider the six families of \PDEs\ listed in \cref{tab:pde-families} below.
All of these \PDEs\ are posed on the domain $\Omega = (0,1)^2$ with coordinates $(\coordOne, \coordTwo)$.
We denote by $u \colon \Omega \to \R$ the \PDE\ solution, on which we impose homogeneous Dirichlet boundary conditions,
by $f \colon \Omega \to \R$ a source term,
and by $\diffOne, \diffTwo, \advOne, \advTwo, k, \reactionCoef, d, \beta \in \R$ different coefficients of the \PDEs.

\begin{table}[htbp]
  \centering
  \small
  \renewcommand{\arraystretch}{1.25}
  \begin{tabular}{@{}llr@{}}
    \toprule
    Family & Equation & Share \\
    \midrule
    Poisson & $-\diffOne \ddOne u - \diffTwo \ddTwo u = f$ & 10\% \\
    Helmholtz & $-\diffOne \ddOne u - \diffTwo \ddTwo u - k^2 u = f$ & 20\% \\
    Advection--diffusion--reaction & $-\diffOne \ddOne u - \diffTwo \ddTwo u + \advOne \dOne u + \advTwo \dTwo u + \reactionCoef\,u = f$ & 20\% \\
    Cubic reaction--diffusion & $-\diffOne \ddOne u - \diffTwo \ddTwo u + \reactionCoef\,u + \beta u^3 = f$ & 20\% \\
    Quadratic--cubic reaction--diffusion & $-\diffOne \ddOne u - \diffTwo \ddTwo u + \reactionCoef\,u + d\,u^2 + \beta u^3 = f$ & 20\% \\
    Advection with nonlinear reaction & $-\diffOne \ddOne u - \diffTwo \ddTwo u + \advOne \dOne u + \advTwo \dTwo u + \reactionCoef\,u + d\,u^2 + \beta u^3 = f$ & 10\% \\
    \bottomrule
  \end{tabular}
  \caption{The six families of \PDEs\ on which one \EQUIP{} model is trained and their shares among the $100{,}000$ \PDE\ instances of the data set.}
  \label{tab:pde-families}
\end{table}

For every \PDE\ of these families we consider two tasks.
In both tasks the equation and its coefficients are known and one of the two functions is observed at $500$ points, which is the setup of DiffusionPDE \cite{huang2024diffusionpde} and its follow-ups (cf., e.g., \cite{yao2025guided,gallon2026physics}).
In the \emph{forward problem} the source term $f$ is observed and the solution $u$ is sought.
In the \emph{inverse problem} the solution $u$ is observed and the source term $f$ is sought.
The observation points are drawn uniformly at random.
Both tasks are sparse reconstruction problems in the sense of \cref{sec:intro}, in which the observations do not determine the solution tuple, but we still refer to them as forward and inverse problems in this section.
Every test problem is obtained from a reference pair $(u, f)$ which solves the \PDE, and we report the relative $L^2$ error between the function which is sought and the corresponding reference function.

\subsection{Setup of EQUIP}
\label{sec:exp-setup} 

As a natural choice for the space of solution tuples we choose $\Functionspace = \pr{H^2(\Omega) \cap H^1_0(\Omega)} \times L^2(\Omega)$, where each element $(u, f) \in \Functionspace$ represents a \PDE\ solution and its source term.\footnote{Here $H^2(\Omega) \cap H^1_0(\Omega)$ is the Sobolev space of twice weakly differentiable functions which vanish on the boundary (see, e.g., \cite[Chapters~5 and~6]{evans2010partial}).}
As \PDE\ residual $\PDEloss$ of a pair $(u, f) \in \Functionspace$ we take the squared $L^2(\Omega)$-norm of the difference between the left-hand side and the right-hand side of the equation in \cref{tab:pde-families}.
For example, for the \PDE\ $-\diffOne \ddOne u - \diffTwo \ddTwo u - k^2 u = f$ of the Helmholtz family we choose the \PDE\ residual
\begin{equation}
\label{eq:exp-residual}
    \norm[\big]{-\diffOne \ddOne u - \diffTwo \ddTwo u - k^2 u - f}_{L^2(\Omega)}^2.
\end{equation}
We approximate this norm by the mean of the squared residual at randomly chosen collocation points (see \cref{app:ae-training,app:inference}).
The set $\PDEstructure$ consists of the equations of \cref{tab:pde-families} in Polish notation, in which the values of the coefficients appear as numbers (see \cref{sec:method-architectures}).

\paragraph{Training data.}
The distribution $\PDEdistribution$ of the training data is given by a distribution over the \PDE\ instances and a distribution over the source terms.
The shares of the six families in the data set are given in \cref{tab:pde-families}.
The coefficients are drawn from uniform or log-uniform distributions which depend on the family (see \cref{app:dataset-generation} for a detailed description).
All coefficients are restricted such that the \PDE\ has a unique solution.
In all six families the source term $f$ is drawn from a Gaussian random field $\mathcal{N}(0, 9\,(-\Delta + 9 I)^{-2})$, where $\Delta$ is the Laplacian with zero Neumann boundary conditions, which is the same distribution as in DiffusionPDE \cite{huang2024diffusionpde}.
The data set consists of $100{,}000$ \PDE\ instances with corresponding solution tuples, of which $90{,}000$ are used for training, $5{,}000$ for validation, and $5{,}000$ for testing.
The reference solutions are computed with a spectral method for the Poisson and Helmholtz families and with a second-order finite difference method, combined with Newton's method for the nonlinear equations, for the other four families.

\paragraph{Models and training.}
We use the architectures of \cref{sec:method-architectures}.
The encoder receives the values of $u$ and $f$ on a uniform $256 \times 256$ grid and returns a latent variable which is a $16 \times 16$ grid of tokens of dimension $32$, so that $\latentDim = 8192$.
The decoder multiplies its output for $u$ by a factor which vanishes on $\partial\Omega$, so that every decoded solution satisfies the boundary condition exactly.
The \FAE\ has approximately $3.2$ million parameters and the denoiser has approximately $2.0$ million parameters.
The training objectives which we use are refinements of \cref{eq:ae-loss,eq:denoiser-loss}.
In particular, the reconstruction term in \cref{eq:ae-loss} combines errors of $u$ and $f$ with errors of the first and second derivatives of $u$ at sampled points.
The denoiser is trained on coordinate-wise standardized latent variables with the loss weighting and the preconditioning of the \EDM\ framework \cite{Karras2022}.
On validation data the \FAE\ reconstructs the solution $u$ with a mean relative $L^2$ error between $0.10\%$ and $0.52\%$ and the source term $f$ with a mean relative $L^2$ error between $2.1\%$ and $2.3\%$, depending on the family (see \cref{tab:autoencoder-validation-derivatives}).
The architectures, the training objectives, and all hyperparameters are specified in \cref{app:architecture,app:ae-training,app:edm-training}.

\paragraph{Sampling.}
For both tasks and all six families we use the same trained model and generate one sample per test problem with \cref{sampling}.
The observation operator $\measurementOperator$ returns the values of the observed function at the $\measurementDim = 500$ observation points.
We use $\nrTimeDiscr = 256$ diffusion steps with $\nrAdamSteps = 4$ Adam updates per diffusion step, followed by $\nrPINNsSteps = 200$ Adam updates of the latent refinement in the forward problem and by $\nrPINNsSteps = 500$ in the inverse problem.
All remaining hyperparameters of the sampling procedure are specified in \cref{app:inference}.

\subsection{Results} 
\label{sec:exp-results}

\paragraph{Comparison with PINNs on the six families.}
\cref{tab:results-families} reports the errors of \EQUIP{} on $500$ test problems per family and task, which are obtained from solution tuples of the test data.
As a baseline which can be applied to all six families we use \PINNs\ \cite{raissi2019physics}.
For every test problem we train a separate \PINN\ with two outputs, which represent $u$ and $f$, using $30{,}000$ Adam updates on a weighted sum of an observation loss and the \PDE\ residual.
The \PINN\ is given the same observations and the same \PDE\ instance as \EQUIP{}.
We report the error of the \PINN\ after these $30{,}000$ updates and at the time at which \EQUIP{} has finished.
Note that our \PINN\ baseline differs from the one in DiffusionPDE \cite{huang2024diffusionpde}, where one network is trained on a data set of complete functions and not separately for every test problem.
This is not the standard use of \PINNs\ \cite{raissi2019physics} and leads to errors above $100\%$ for the Poisson and Helmholtz equations, whereas the errors of our \PINNs\ for these two families are between $18\%$ and $51\%$.
The results show that \EQUIP{} is more accurate than the \PINNs\ in all cases at matched time and in 10 of 12 cases after $30{,}000$ updates, and that the differences are largest in the inverse problem.

\begin{table}[htbp]
\centering
\small
\renewcommand{\arraystretch}{1.08}
\setlength{\tabcolsep}{4pt}
\begin{tabular}{@{}llrrr@{}}
\toprule
Family & Task & \EQUIP{} & \PINN\ ($30$k) & \PINN\ (matched time) \\
\midrule
Poisson
  & Forward & \textbf{5.19}  & 18.08 & 25.69 \\
  & Inverse & \textbf{9.04}  & 50.23 & 61.12 \\
\addlinespace
Helmholtz
  & Forward & \textbf{6.76}  & 28.82 & 14.98 \\
  & Inverse & \textbf{9.98}  & 46.68 & 64.26 \\
\addlinespace
Advection--diffusion--reaction
  & Forward & 4.56 & \textbf{2.96} & 11.66 \\
  & Inverse & \textbf{10.20} & 30.42 & 41.87 \\
\addlinespace
Cubic reaction--diffusion
  & Forward & \textbf{4.46}  & 4.97  & 23.68 \\
  & Inverse & \textbf{10.97} & 18.26 & 24.57 \\
\addlinespace
Quadratic--cubic reaction--diffusion
  & Forward & \textbf{4.75}  & 4.90  & 21.93 \\
  & Inverse & \textbf{10.84} & 18.20 & 24.60 \\
\addlinespace
Advection with nonlinear reaction
  & Forward & 5.15 & \textbf{3.30} & 12.25 \\
  & Inverse & \textbf{10.10} & 31.34 & 42.54 \\
\bottomrule
\end{tabular}
\caption{Mean relative $L^2$ errors (in \%) of the unobserved function on $500$ test problems per family with $500$ observations each.}
\label{tab:results-families}
\end{table}

\paragraph{Comparison with diffusion models trained for one PDE.}
\cref{tab:results-benchmarks} compares \EQUIP{} with diffusion models from the literature which have been evaluated on the Poisson and Helmholtz benchmarks of DiffusionPDE \cite{huang2024diffusionpde}, that is, on the Poisson equation with $\diffOne = \diffTwo = 1$ and on the Helmholtz equation with $\diffOne = \diffTwo = 1$ and $k = 1$.
All of these models are trained separately for each of the two \PDEs, whereas we use the same \EQUIP{} model as for the six families above.
The results show that in the inverse problem \EQUIP{} has the lowest error of all diffusion models on both \PDEs, and that in the forward problem its error lies within the range of the other diffusion models.
To the best of our knowledge, the errors of \EQUIP{} in the inverse problem are the lowest errors which have been reported for diffusion models on the data of these two benchmarks.

\begin{table}[htbp]
\centering
\small
\renewcommand{\arraystretch}{1.15}
\begin{tabular*}{\linewidth}{@{}l@{\extracolsep{\fill}}cccc@{}}
\toprule
Method & \multicolumn{2}{c}{Poisson} & \multicolumn{2}{c}{Helmholtz} \\
\cmidrule(lr){2-3}\cmidrule(lr){4-5}
       & Forward & Inverse & Forward & Inverse \\
\midrule
\EQUIP{} (one model for six families) & 4.40 & \textbf{9.02} & 3.22 & \textbf{9.52} \\
\addlinespace
DiffusionPDE \cite{huang2024diffusionpde} & 4.88 & 21.10 & 12.64 & 19.07 \\
FunDPS \cite{yao2025guided}       & \textbf{1.99} & 20.47 & \underline{2.13} & 17.16 \\
Equi-FunDPS \cite{tolooshams2025equireg} & -- & -- & \textbf{2.12} & 15.91 \\
PISD \cite{gallon2026physics}         & \underline{3.08} & 13.81 & 3.47 & 12.76 \\
DDIS \cite{lin2026decoupled}         & -- & \underline{12.32} & -- & \underline{12.20} \\
\noalign{\vskip 3pt\hbox to \hsize{\leaders\hbox to 4pt{\hss.\hss}\hfill}\vskip 3pt}
SCOPE \cite{xu2026scope} (deterministic, not a diffusion model) & 1.67 & 9.43 & 1.63 & 8.64 \\
\bottomrule
\end{tabular*}
\caption{Relative $L^2$ errors (in \%) of the unobserved function on the Poisson and Helmholtz benchmarks of DiffusionPDE with $500$ observations.
The errors of the other methods are taken from the literature.
Among the diffusion models the lowest error in each column is printed in bold and the second lowest is underlined.}
\label{tab:results-benchmarks}
\end{table}

For reference, \cref{tab:results-benchmarks} also lists SCOPE \cite{xu2026scope}, which is not a diffusion model but a deterministic network which is trained for one \PDE\ to map sparse observations to the complete functions in a single forward pass.
We do not consider SCOPE a direct competitor, since it returns a single prediction instead of samples, has to be trained on the kinds of observations to which it is applied, and does not use the \PDE\ residual.
In the inverse problem the errors of \EQUIP{} are on par with those of SCOPE, whereas SCOPE is more accurate in the forward problem.

\begin{table}[htbp]
    \centering
    \small
    \begin{tabular}{@{}lr@{}}
        \toprule
        Method       & Median time (s) \\
        \midrule
        \EQUIP{}     & \textbf{76.70} \\
        FunDPS       & 120.75         \\
        DiffusionPDE & 126.33         \\
        \PINN\ & 224.06 \\
        \bottomrule
    \end{tabular}
    \caption{Median sampling time for one inverse problem for the Poisson equation with $500$ observations of $u$ on one RTX 4090, measured over $10$ test problems.}
    \label{tab:latency}
\end{table}

\begin{figure}[htbp]
    \centering
    \includegraphics[width=\linewidth]{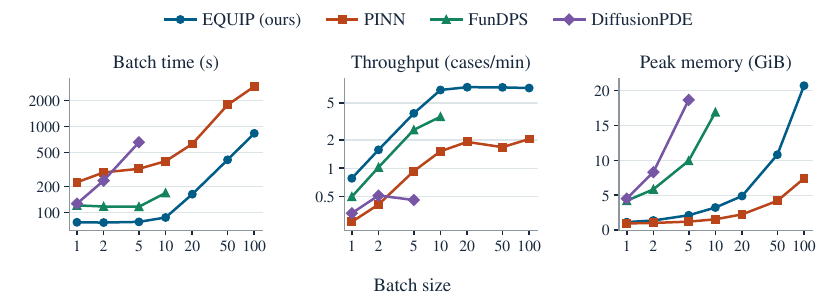}
    \caption{Inverse problem for the Poisson equation with $500$ observations of $u$ on one RTX 4090 with a memory budget of $25$~GB.
    The panels show the median time per batch, the throughput, and the peak memory for increasing batch size.}
    \label{fig:timing}
\end{figure}

\paragraph{Computational cost.}
We compare the computational cost of \EQUIP{}, FunDPS, DiffusionPDE, and the \PINN\ baseline with $30{,}000$ updates for the inverse problem of the Poisson benchmark on one RTX 4090.
\cref{tab:latency} reports the median sampling time for a single test problem over $10$ test problems.
\EQUIP{} needs $76.7$ seconds and is the fastest of the compared methods.
\cref{fig:timing} shows the time, the throughput, and the peak memory when several test problems are solved in one batch.
\EQUIP{} reaches a throughput of $7.36$ test problems per minute at batch size $20$, whereas FunDPS and DiffusionPDE exceed the memory budget of $25$~GB at batch sizes $20$ and $7$, respectively.
The \PINNs\ need less memory but have a lower throughput because of their longer optimization.

\section{Conclusion}
\label{sec:conclusion}

We have introduced \EQUIP{}, a latent diffusion model which is trained on a whole class of \PDEs\ and receives a symbolic representation of the equation as conditioning input.
To the best of our knowledge, \EQUIP{} is the first generative model for \PDEs\ whose conditioning input describes the equation itself, thus bringing the approach of equation-conditioned foundation models from operator learning such as PROSE \cite{liu2024prose} to diffusion models.
\EQUIP{} jointly generates \PDE\ solutions and their input functions and imposes the observations and the \PDE\ at sampling time, so that the same model can be applied to forward and inverse problems without retraining.
We have demonstrated the effectiveness of \EQUIP{} by training a single model on six families of linear and nonlinear stationary \PDEs.
In the inverse problem \EQUIP{} is clearly more accurate than \PINNs\ in all six families and achieves on the Poisson and Helmholtz benchmarks lower errors than all existing diffusion models from the literature which are trained specifically for one of these equations.

Our experiments are restricted to stationary \PDEs\ with constant coefficients on the unit square and to \PDEs\ of the families on which \EQUIP{} is trained.
Natural next steps towards a diffusion foundation model for \PDEs\ are therefore the training on larger classes of \PDEs, in particular on time-dependent \PDEs, and tests on \PDEs\ outside of the families seen in training.

\section*{Acknowledgments}
This work has been partially funded by the National Science Foundation of China (NSFC) under grant number W2531010.
Calculations for this publication were performed on the HPC cluster PALMA II of the University of M\"unster, subsidised by the DFG (INST 211/667-1).
Moreover, we gratefully acknowledge the Cluster of Excellence EXC 2044/2--390685587, Mathematics M\"unster: Dynamics-Geometry-Structure funded by the Deutsche Forschungsgemeinschaft (DFG, German Research Foundation).
We also thank Arnulf Jentzen for helpful discussions.

\bibliographystyle{acm}
\bibliography{ref_foundationDM.bib}

\newpage
\appendix

\section{Experiment description}

\subsection{Data set generation}
\label{app:dataset-generation}

\newcommand{\unifDistr}[1]{\mathcal{U}_{#1}}            %
\newcommand{\logUnifDistr}[1]{\log\mathcal{U}_{#1}}     %
\newcommand{\firstEigenvalue}{\lambda_1}                %
\newcommand{\meshSize}{h}                               %
\newcommand{\maxWavenumber}{k_{\max}}                   %

Each data set entry is constructed by sampling a \PDE\ instance of one of the six families in \cref{tab:pde-families} and a source term $f$, then numerically solving for the corresponding solution $u$ on $\Omega=(0,1)^2$ with homogeneous Dirichlet boundary conditions.
The coefficients of the \PDE\ instances are constant in space.
The shares of the six families among the $100{,}000$ data set entries are given in \cref{tab:pde-families}.

\subsubsection{Sampling the PDE instances}
We denote by $\unifDistr{I}$ and $\logUnifDistr{I}$ the uniform and the log-uniform distribution on an interval $I$ and by $\firstEigenvalue = \pi^2(\diffOne + \diffTwo)$ the smallest eigenvalue of the operator $-\diffOne \ddOne - \diffTwo \ddTwo$ with homogeneous Dirichlet boundary conditions.
All random variables are sampled independently unless stated otherwise.
In every family a part of the \PDE\ instances has isotropic diffusion, that is, $\diffOne = \diffTwo$, and in the remaining \PDE\ instances $\diffOne$ and $\diffTwo$ are sampled independently.
The coefficients of the six families are sampled as follows.

\paragraph{Poisson.}
With probability $1/4$ we set $\diffOne = \diffTwo = 1$, which corresponds to the Poisson benchmark of DiffusionPDE \cite{huang2024diffusionpde}, and otherwise we draw $\diffOne, \diffTwo \sim \unifDistr{[0.5,1.5]}$.

\paragraph{Helmholtz.}
We set $\diffOne = \diffTwo = 1$ with probability $1/4$ and otherwise
draw $\diffOne, \diffTwo \sim \unifDistr{[0.5,1.5]}$.
The probability $1/4$ is split between the case $k = 1$
with probability $1/10$, which corresponds to the Helmholtz
benchmark of DiffusionPDE, and the case of a variable wavenumber
with probability $3/20$.
In all cases with variable wavenumber, we draw
$k \sim \unifDistr{[1,7]}$ and repeat the draw until
\begin{equation}
\label{eq:resonance-condition}
    \min_{m, n \in \N} \abs[\big]{\pi^2 (\diffOne m^2 + \diffTwo n^2) - k^2}
    \geq \tfrac{3}{2} k,
\end{equation}
ensuring that $k^2$ is sufficiently separated from all eigenvalues
of the operator $-\diffOne \ddOne - \diffTwo \ddTwo$ with
homogeneous Dirichlet boundary conditions.

\paragraph{Advection--diffusion--reaction.}
We draw $\diffOne \sim \logUnifDistr{[0.02,0.05]}$, set $\diffTwo = \diffOne$ with probability $1/4$, and draw $\diffTwo \sim \logUnifDistr{[0.02,0.05]}$ otherwise.
The velocity is $(\advOne, \advTwo) = v (\cos\theta, \sin\theta)$ with $v \sim \unifDistr{[0.25,1]}$ and $\theta \sim \unifDistr{[0,2\pi]}$.
We repeat the draw of $\diffOne$, $\diffTwo$, $\advOne$, and $\advTwo$ until $\diffOne \ge 6 \meshSize \abs{\advOne}$ and $\diffTwo \ge 6 \meshSize \abs{\advTwo}$, where $\meshSize = 1/255$ is the mesh size of the $256 \times 256$ grid, so that the characteristic boundary-layer thickness
$a_j/\abs{b_j}$ is at least six mesh sizes for each
$j \in\{1,2\}$ with $b_j \neq 0$.
The reaction coefficient is $\reactionCoef = 0$ with probability $1/5$ and $\reactionCoef \sim \unifDistr{[0,2]}$ otherwise.

\paragraph{Cubic reaction--diffusion.}
We draw $\diffOne$ and $\diffTwo$ as in the advection--diffusion--reaction family with the interval $[0.001,0.05]$ instead of $[0.02,0.05]$, and we draw $\beta \sim \logUnifDistr{[1,30]}$.
The reaction coefficient is $\reactionCoef = -\rho \firstEigenvalue$ with $\rho \sim \unifDistr{[0,0.9]}$ with probability $1/5$, $\reactionCoef = 0$ with probability $4/25$, and $\reactionCoef \sim \logUnifDistr{[0.1,10]}$ with probability $16/25$.
For $\reactionCoef < 0$ this is a stationary equation of Allen--Cahn type with a source term.

\paragraph{Quadratic--cubic reaction--diffusion.}
We draw $\diffOne$, $\diffTwo$, and $\beta$ as in the cubic reaction--diffusion family.
The reaction coefficient is $\reactionCoef = -\rho \firstEigenvalue$ with $\rho \sim \unifDistr{[0,0.9]}$ with probability $1/5$ and $\reactionCoef \sim \logUnifDistr{[0.1,10]}$ otherwise.
The quadratic coefficient is $d = \eta \pr{3 \beta \reactionCoef}^{1/2}$ if $\reactionCoef > 0$ and $d = \eta \pr{3 \beta (\firstEigenvalue + \reactionCoef)}^{1/2}$ if $\reactionCoef < 0$, where $\eta \sim \unifDistr{[-0.8,0.8]}$.

\paragraph{Advection with nonlinear reaction.}
We draw $\diffOne$, $\diffTwo$, $\advOne$, and $\advTwo$ as in the advection--diffusion--reaction family and $\beta$, $\reactionCoef$, and $d$ as in the quadratic--cubic reaction--diffusion family.
\paragraph{Unique solvability.}
In the three families with a nonlinear reaction term these choices imply $\firstEigenvalue + \reactionCoef - d^2/(3\beta) > 0$, where $d = 0$ in the cubic reaction--diffusion family, which ensures that the \PDE\ has a unique solution.

\subsubsection{Sampling the source term}
Independently of the \PDE\ instance, we generate $f$ using the cosine Gaussian random-field construction of DiffusionPDE \cite{huang2024diffusionpde}, that is,
\begin{equation}
\label{eq:source-term}
f(\coordOne,\coordTwo)=
\sum_{\substack{m,n=0\\m+n>0}}^{127}
\frac{-3\,\xi_{mn}}{\pi^2(m^2+n^2)+9}\,
\phi_m(T(\coordOne))\,\phi_n(T(\coordTwo)),
\end{equation}
where $\xi_{mn}\sim\mathcal N(0,1)$ are independent, $T(s)=(127s+\tfrac12)/128$, $\phi_0(s)=1$, and $\phi_j(s)=\sqrt{2}\cos(j\pi s)$ for $j\geq1$.
The expansion has 128 modes per spatial direction and the constant coefficient is removed.
The coordinate map $T$ is chosen such that the values of $f$ on the uniform $128\times128$ grid which includes the boundary agree with the inverse discrete cosine transform by which DiffusionPDE generates its source terms.
Up to the truncation of the expansion, the removed constant coefficient, and the coordinate map $T$, \cref{eq:source-term} is a sample of the Gaussian random field $\mathcal{N}(0, 9\,(-\Delta + 9 I)^{-2})$ in \cref{sec:exp-setup}.
All six families use the same distribution of the source term.
No additional random amplitude multiplier or normalization by
the norm of the realized source term is applied.

\subsubsection{Reference solutions and accuracy checks}
\newcommand{\zerothOrderCoef}{q}   %
The equations of the Poisson and Helmholtz families are of the form
$-\diffOne\partial^2u/\partial \coordOne^2-\diffTwo\partial^2u/\partial \coordTwo^2+\zerothOrderCoef u=f$,
with $\zerothOrderCoef=0$ for Poisson and $\zerothOrderCoef=-k^2$ for Helmholtz.
We expand the solution in the normalized Dirichlet sine basis
$\psi_m(s)=\sqrt{2}\sin(m\pi s)$.
Writing
\begin{equation}
f_{mn}=\int_\Omega
f(\coordOne,\coordTwo)\psi_m(\coordOne)\psi_n(\coordTwo)\,\mathrm d\coordOne\,\mathrm d\coordTwo,
\end{equation}
the truncated solution is
\begin{equation}
u_R(\coordOne,\coordTwo)=
\sum_{m,n=1}^{R}
\frac{f_{mn}}
{\pi^2(\diffOne m^2+\diffTwo n^2)+\zerothOrderCoef}\,
\psi_m(\coordOne)\psi_n(\coordTwo).
\end{equation}
The source coefficients $f_{mn}$ are computed using analytical
integrals between the cosine basis of the source term and the sine basis.
The sine expansion satisfies the homogeneous boundary condition
exactly. We compare truncations with $R=256,512,1024$ modes per
direction and use the finest expansion as the reference candidate.

For the remaining four families, we discretize the diffusion
and advection terms using second-order centered finite
differences on grids with 256 and 511 nodes per direction,
including the boundary. Homogeneous Dirichlet values are
imposed directly. The linear advection--diffusion--reaction
system is solved by sparse LU factorization. For nonlinear
equations, we use Newton iterations with backtracking,
solving each Jacobian system by sparse LU factorization.
The initial guess is obtained from the linearized equation
on the coarser grid and by interpolating the coarse solution
on the finer grid.

Newton iterations stop when the algebraic residual, normalized
by the discrete source norm, falls below $10^{-10}$, with
at most 40 updates. All finite-difference solutions undergo
a final residual check with tolerance $10^{-8}$.

\subsubsection{Stored data and derivative targets}
For each accepted solution tuple, we store $u$ and $f$ on a $256\times256$ grid.
We also sample 1,024 points uniformly over the domain and 128 points
in a strip of width $6/255$ adjacent to each of its four sides.
At these 1,536 additional points, we store the coordinates,
the values of $u$ and $f$, and the first derivatives
$\partial u/\partial \coordOne$ and $\partial u/\partial \coordTwo$.
The additional boundary samples provide greater coverage near the
boundary, while the stored derivatives serve as gradient targets
during autoencoder training.

For Poisson and Helmholtz, solution values and derivatives are
computed by evaluating and differentiating the sine expansion.
For the remaining families, we fit a cubic spline to the fine-grid
numerical solution and evaluate the spline and its first derivatives
at the sampled points. Source values are evaluated directly from
the continuous cosine expansion.

For Helmholtz, the stored boundary values of $f$ are set to zero
to match the data set in \cite{huang2024diffusionpde} (see also \cref{app:architecture}). This affects only the
saved boundary entries; the solver uses the original continuous
source.

The final data set contains 90,000 training, 5,000 validation
and 5,000 test samples.

\subsection{Architecture}
\label{app:architecture}

Our model combines a vision-transformer \cite{dosovitskiy2021image} encoder, a continuous
decoder based on the \CViT\ \cite{wang2025cvit}, and an equation-conditioned latent diffusion denoiser.
The encoder and decoder learn a joint representation of the
solution and source term without sample-dependent PDE
conditioning. The denoiser receives the equation through a
separate transformer encoder of its Polish representation \cite{liu2024prose}.
The main architecture settings are summarized in
\cref{tab:architecture}.

\paragraph{Encoder.}
The encoder receives the normalized solution and source term
on the $256\times256$ grid, together with their spatial
coordinates. A convolutional stem extracts local features,
which are grouped into nonoverlapping $8\times8$ patches.
Their projections are added to direct projections of the
input field patches and supplemented with positional features.

Four transformer blocks of width 160 allow information from
distant regions to interact, capturing spatial relationships
between the solution and source. Neighboring $2\times2$ groups
of tokens are then merged and processed by one additional
transformer block. A final projection produces a
$16\times16\times32$ latent variable, containing 8192 values.
This compression preserves a spatial organization while reducing
the dimension on which diffusion operates.

\paragraph{Continuous decoder.}
The decoder returns both functions from the latent variable and a query coordinate $(\coordOne,\coordTwo)$.
It uses the same hidden width of 160 as the encoder.
One self-attention block processes the latent tokens, followed
by two cross-attention blocks through which each spatial query
accesses the latent information.

Query coordinates are represented using Fourier features \cite{tancik2020fourier} and
smooth Gaussian interpolation of a learned spatial feature grid.
These provide explicit position information and flexible learned
features. A distance-dependent attention bias allows queries to
favor nearby latent regions while retaining access to information
from the whole domain.

Each query is evaluated independently of the other query points,
so the decoder can be used at arbitrary observation and collocation
locations. Its smooth coordinate dependence allows first and second
spatial derivatives to be computed by automatic differentiation.
Multiplying the solution output by $16\coordOne(1-\coordOne)\coordTwo(1-\coordTwo)$ enforces the
homogeneous Dirichlet condition exactly.

\paragraph{Normalization of the functions.}
The encoder and the decoder work with the normalized functions $u/s_u$ and $f/s_f$, where the scales $s_u,s_f>0$ are fixed root-mean-square values of $u$ and $f$ which are computed separately for each \PDE\ family from the training data (see \cref{app:ae-training}).
The inputs of the encoder are divided by these scales and the outputs of the decoder are multiplied by them.
The encoder and the decoder therefore depend on the \PDE\ family through the two constants $s_u$ and $s_f$, and on nothing else of the \PDE\ instance.
For the Helmholtz family the decoder in addition returns $f=0$ at query points on $\partial\Omega$, in accordance with the stored boundary values of $f$ in this family (see \cref{app:dataset-generation}).

\paragraph{Symbolic representation.}
A \PDE\ instance is represented as a sequence of tokens in Polish notation \cite{liu2024prose}, in which every operator precedes its operands.
The vocabulary consists of the operators \texttt{EQ}, \texttt{ADD}, \texttt{MUL}, \texttt{POW}, \texttt{D1}, and \texttt{D2}, the function symbols \texttt{U} and \texttt{F}, and the number token \texttt{COEF}, which carries a real value.
An equation is encoded as \texttt{EQ}, followed by the encoding of its left-hand side and by \texttt{F}.
The terms of the left-hand side are joined by \texttt{ADD}.
A diffusion term $-\diffOne\,\partial^2u/\partial \coordOne^2$ is encoded as \texttt{MUL COEF D1 D1 U} with the value $-\diffOne$, a reaction term such as $\beta u^3$ as \texttt{MUL COEF POW U COEF} with the values $\beta$ and $3$, and an advection term $\advOne\,\partial u/\partial \coordOne$ as \texttt{D1 MUL COEF POW U COEF} with the values $\advOne$ and $1$.
Signs are carried by the values of the coefficients, every power is written explicitly, including the power $1$, and terms with zero coefficients are omitted.
For example, the Helmholtz equation $-\diffOne\,\partial^2u/\partial \coordOne^2-\diffTwo\,\partial^2u/\partial \coordTwo^2-k^2u=f$ is encoded as
\begin{equation}
\texttt{EQ ADD MUL COEF D1 D1 U ADD MUL COEF D2 D2 U MUL COEF POW U COEF F}
\end{equation}
with the values $-\diffOne$, $-\diffTwo$, $-k^2$, and $1$ of the four number tokens.
All sequences are padded to a common length.

\paragraph{Equation encoder.}
The PDE is represented as a sequence of Polish-notation
tokens describing its operators, numerical coefficients,
and powers. Terms with zero coefficients are omitted.
Learned token and positional embeddings represent the
symbolic structure. For each numerical value $v$, representing
a coefficient or exponent, the features
$v/100$ and $\operatorname{sign}(v)\log(1+|v|)$ pass through
a two-layer network. Its output is added to the embedding
of the corresponding numerical token.

Two transformer blocks of width 64 and four attention heads
process the sequence, with padding tokens excluded from
attention. The output vectors are averaged over the
non-padding tokens and projected to a conditioning vector
of width 128. This equation encoder is trained jointly
with the denoiser.

\paragraph{Denoiser.}
The denoiser processes the noisy latent variable using
six transformer blocks of width 128 and eight attention
heads. Self-attention operates globally over the 256 spatial
latent tokens. Fourier features of their coordinates and
learned relative-position biases provide spatial information.
Operating on this compressed representation reduces the
cost of global attention compared with the physical grid.

The equation embedding is added to a noise-level embedding.
Their sum conditions each transformer block through
adaptive layer normalization \cite{peebles2023scalable}, providing shifts, scales,
and residual gates for its attention and feed-forward
branches. A final projection restores the original latent
dimensions. The transformer output is combined with the
noisy input through the standard EDM preconditioning \cite{Karras2022}
described in \cref{app:edm-training}.

\begin{table*}[t!]
\centering
\small
\setlength{\tabcolsep}{6pt}
\renewcommand{\arraystretch}{1.2}
\begin{tabular}{@{}lcccc@{}}
\hline
Setting & Encoder & Decoder & Denoiser backbone & Equation encoder \\
\hline
Hidden width & 160 & 160 & 128 & 64 \\
Attention heads & 8 & 8 & 8 & 4 \\
Self-attention blocks & $4+1$ & 1 & 6 & 2 \\
Cross-attention blocks & 0 & 2 & 0 & 0 \\
Feed-forward hidden width & 640 / 320 & 320 & 512 & 128 \\
Spatial latent layout
& $16\times16\times32$
& $16\times16\times32$
& $16\times16\times32$
& -- \\
\hline
\end{tabular}
\caption{Main architecture settings. The encoder uses four
self-attention blocks before spatial merging and one
afterwards. The autoencoder has approximately 3.21 million
parameters; the denoiser, including its equation encoder,
has approximately 1.99 million.}
\label{tab:architecture}
\end{table*}

\subsection{Autoencoder training}
\label{app:ae-training}

\paragraph{Autoencoder training loss.}
For each training pair $(\dataFunction,\dataPDE)$, write $\dataFunction=(u,f)$ and
$\widehat{\dataFunction}=(\widehat u,\widehat f)$ for the reference and
reconstructed functions. Throughout this subsection, $\mathcal A$
denotes the differential operator associated with $\dataPDE$.
The reconstruction points $Q$ comprise 512
points selected from the stored interior queries and 512 grid entries along one complete
row and one complete column, with 256 points on each line. This gives
1,024 entries in total, with the intersection counted twice. The query
selection and line positions are resampled between epochs. The two
lines provide equally spaced neighbors for approximating
$\partial u/\partial \coordOne$ and $\partial^2u/\partial \coordOne^2$ along the
$\coordOne$-direction, and $\partial u/\partial \coordTwo$ and
$\partial^2u/\partial \coordTwo^2$ along the $\coordTwo$-direction. This supplies many
derivative targets while evaluating the decoder at only 512 grid
entries, rather than all $256^2=65{,}536$ grid points.

The functions and their derivatives can have very different magnitudes
across PDE families. We normalize the loss components to reduce these
scale differences and prevent large-amplitude quantities from dominating
training. The scales $s_u,s_f$ %
are fixed root-mean-square values computed separately
for each family from the stored training query values. %
A superscript $\mathrm n$ denotes normalization; in particular,
\begin{equation}
u^{\mathrm n}=\frac{u}{s_u},\qquad
\widehat u^{\mathrm n}=\frac{\widehat u}{s_u},
\qquad f^{\mathrm n}=\frac{f}{s_f},\qquad
\widehat f^{\mathrm n}=\frac{\widehat f}{s_f},
\end{equation}
where $\widehat u,\widehat f$ are predictions in physical units and
$\widehat u^{\mathrm n},\widehat f^{\mathrm n}$ are the normalized
decoder outputs. 

Finite-difference errors are normalized by the magnitude of the
corresponding reference derivatives. Let $u_{p,q}$, $p,q\in \{0,1,\ldots,255\}$ denote the reference
solution on the grid, with spacing $h=1/255$. For the two coordinate directions, define
\begin{equation}
\begin{aligned}
E_{1,1}(u)
&=\frac{1}{254^2}\sum_{p,q=1}^{254}
\left(\frac{u_{p+1,q}-u_{p-1,q}}{2h}\right)^2 \qquad E_{2,1}(u)
&=\frac{1}{254^2}\sum_{p,q=1}^{254}
\left(\frac{u_{p+1,q}-2u_{p,q}+u_{p-1,q}}{h^2}\right)^2\\
E_{1,2}(u)
&=\frac{1}{254^2}\sum_{p,q=1}^{254}
\left(\frac{u_{p,q+1}-u_{p,q-1}}{2h}\right)^2 \qquad E_{2,2}(u)
&=\frac{1}{254^2}\sum_{p,q=1}^{254}
\left(\frac{u_{p,q+1}-2u_{p,q}+u_{p,q-1}}{h^2}\right)^2.
\end{aligned}
\end{equation}
Thus, $E_{r,j}(u)$
is the mean squared reference derivative of order $r\in\{1,2\}$ in direction
$j\in\{1,2\}$, approximated by finite differences over the full interior grid.
Its square root gives the RMS magnitude used to normalize the error.

We denote by $\overline E_{r,j}$ the average of $E_{r,j}(u)$ over
training solutions in the same PDE family and set
\begin{equation}
s_{\mathrm{FD},r,j}
=\sqrt{\max\{E_{r,j}(u),10^{-4}\overline E_{r,j},10^{-30}\}}.
\end{equation}
The training-family average provides a lower bound when a particular
solution has very small derivatives, while $10^{-30}$ ensures
a strictly positive scale.

Let $Q=(\boldsymbol p_i)_{i\in\{1,\ldots,1024\}}$ be the list of reconstruction
points, including the 512 interior queries and the 512 entries on the
sampled grid lines. Write $u_i^{\mathrm n}=u^{\mathrm n}(\boldsymbol p_i)$
and $f_i^{\mathrm n}=f^{\mathrm n}(\boldsymbol p_i)$, with analogous
notation for the predictions. The reconstruction loss is
\begin{equation}
\ell_{\mathrm{rec}}=\frac12\Bigg[
\frac1{1024}\sum_{i=1}^{1024}(\widehat u_i^{\mathrm n}-u_i^{\mathrm n})^2
+\frac1{1024}\sum_{i=1}^{1024}(\widehat f_i^{\mathrm n}-f_i^{\mathrm n})^2
+0.1\,\frac{\sqrt{\sum_{i=1}^{1024}(\widehat u_i^{\mathrm n}-u_i^{\mathrm n})^2}}
{\sqrt{\sum_{i=1}^{1024}(u_i^{\mathrm n})^2}}
+0.1\,\frac{\sqrt{\sum_{i=1}^{1024}(\widehat f_i^{\mathrm n}-f_i^{\mathrm n})^2}}
{\sqrt{\sum_{i=1}^{1024}(f_i^{\mathrm n})^2}}
\Bigg].
\end{equation}
The first two terms measure mean squared reconstruction errors;
the remaining terms measure relative errors. 

For derivative supervision, we compare centered finite differences
along the two sampled grid lines, using the grid notation $u_{p,q}$
introduced above. Along the line in the $\coordOne$-direction, $q$ is fixed
and $p$ varies; along the line in the $\coordTwo$-direction, $p$ is fixed
and $q$ varies. Let the prediction error in physical units be
\begin{equation}
e_{p,q}=\widehat u_{p,q}-u_{p,q}
=s_u\bigl(\widehat u_{p,q}^{\mathrm n}-u_{p,q}^{\mathrm n}\bigr),
\qquad \text{with } p,q\in\{0,\ldots,255\}.
\end{equation}
Since finite differences are linear, applying a stencil to $e$
gives the difference between the predicted and reference derivatives.
Let $q=q_0$ denote the sampled line in the $\coordOne$-direction and
$p=p_0$ the sampled line in the $\coordTwo$-direction. We obtain
\begin{equation}
\begin{aligned}
\ell_{\mathrm{FD},1}
&=\frac1{2\cdot254}\Bigg[
\sum_{p=1}^{254}
\left(\frac{e_{p+1,q_0}-e_{p-1,q_0}}
{2h\,s_{\mathrm{FD},1,1}}\right)^2
+\sum_{q=1}^{254}
\left(\frac{e_{p_0,q+1}-e_{p_0,q-1}}
{2h\,s_{\mathrm{FD},1,2}}\right)^2
\Bigg],\\
\ell_{\mathrm{FD},2}
&=\frac1{2\cdot254}\Bigg[
\sum_{p=1}^{254}
\left(\frac{e_{p+1,q_0}-2e_{p,q_0}+e_{p-1,q_0}}
{h^2\,s_{\mathrm{FD},2,1}}\right)^2
+\sum_{q=1}^{254}
\left(\frac{e_{p_0,q+1}-2e_{p_0,q}+e_{p_0,q-1}}
{h^2\,s_{\mathrm{FD},2,2}}\right)^2
\Bigg].
\end{aligned}
\end{equation}
Each loss averages the squared normalized derivative errors over
the 254 interior positions of both sampled lines.

At 128 of the sampled off-grid points, we also supervise automatically
differentiated gradients and the PDE residual. We index these points
first in $Q$, so they are the points $\boldsymbol p_i$, $i=1,\ldots,128$.
Let $g_{1,i},g_{2,i}$ be the stored reference gradients at these points,
obtained by differentiating the spectral solution for Poisson and
Helmholtz, or the smooth interpolation of the numerical solution for
the other families. The gradient scales $s_{g,1},s_{g,2}$ are fixed
root mean squared values computed separately for each PDE family from the stored
training gradients. We define
\begin{equation}
g_{1,i}^{\mathrm n}=\frac{g_{1,i}}{s_{g,1}},\qquad
g_{2,i}^{\mathrm n}=\frac{g_{2,i}}{s_{g,2}},\qquad
\widehat g_{1,i}^{\mathrm n}
=\frac{s_u}{s_{g,1}}
\frac{\partial\widehat u^{\mathrm n}}{\partial \coordOne}(\boldsymbol p_i),
\qquad
\widehat g_{2,i}^{\mathrm n}
=\frac{s_u}{s_{g,2}}
\frac{\partial\widehat u^{\mathrm n}}{\partial \coordTwo}(\boldsymbol p_i),
\qquad
\mathcal A^{\mathrm n}[w]=\frac{\mathcal A[s_u w]}{s_f}.
\end{equation}
The factors $s_u/s_{g,1}$ and $s_u/s_{g,2}$ account for the different
field and gradient scales. The normalized operator $\mathcal A^{\mathrm n}$
applies the physical PDE operator, with its known coefficients,
before normalizing its output by the source scale. The losses are
\begin{equation}
\begin{aligned}
\ell_{\mathrm{grad}}
&=\frac1{2\cdot128}\Bigg[
\sum_{i=1}^{128}
(\widehat g_{1,i}^{\mathrm n}-g_{1,i}^{\mathrm n})^2
+\sum_{i=1}^{128}
(\widehat g_{2,i}^{\mathrm n}-g_{2,i}^{\mathrm n})^2
\Bigg],\\
\ell_{\mathrm{PDE}}
&=\frac1{128}\sum_{i=1}^{128}
\left(
\mathcal A^{\mathrm n}[\widehat u^{\mathrm n}](\boldsymbol p_i)
-f_i^{\mathrm n}
\right)^2.
\end{aligned}
\end{equation}
For the gradient and PDE losses, derivatives of the prediction are computed by automatic
differentiation with respect to the physical coordinates.
The PDE loss uses the reference source $f_i^{\mathrm n}$, so errors
in the predicted source cannot compensate for errors in the
reconstructed solution.

The final objective is the batch average of
\begin{equation}
\ell_t=\ell_{\mathrm{rec}}+
10^{-2}\ell_{\mathrm{FD},1}+10^{-3}\ell_{\mathrm{FD},2}
+I_t\left(0.03\ell_{\mathrm{grad}}+0.01\ell_{\mathrm{PDE}}\right).
\end{equation}

The indicator $I_t$ activates the automatic-differentiation
terms every fourth update; the finite-difference terms are evaluated
at every update. Spatial differentiation holds the latent variable and coefficients fixed, while backpropagation of the
combined loss jointly updates the encoder and
decoder.
In terms of \cref{eq:ae-loss}, the losses $\ell_{\mathrm{rec}}$, $\ell_{\mathrm{FD},1}$, $\ell_{\mathrm{FD},2}$, and $\ell_{\mathrm{grad}}$ together take the role of the reconstruction term, where the three derivative losses account for the derivatives of $u$ in the norm of $\Functionspace$, and $\ell_{\mathrm{PDE}}$ takes the role of the residual penalty.

We optimized this objective for 120 epochs (675,000 updates) using
AdamW \cite{loshchilov2019decoupled} on four RTX 4090 GPUs, with four training samples per GPU, weight decay
$10^{-4}$ and gradient-norm clipping at one. The learning rate followed
a cosine decrease from $5\times10^{-5}$ to $4.5\times10^{-5}$ over the
first 80 epochs, then a cosine decrease to $5\times10^{-6}$ over the next
20 epochs, and remained constant for the final 20 epochs. This
learning-rate schedule is separate from the initial ramp of the
derivative-loss weights.
Training required approximately 13 hours of wall-clock time,
including validation and checkpointing.

\paragraph{Autoencoder validation.}
\cref{tab:autoencoder-validation-derivatives} reports validation
results for the best checkpoint on 30 validation samples per \PDE\ family. For each sample, the errors of $u$ and $f$ are
evaluated at 512 fixed query points, while automatically differentiated
first derivatives are compared with the stored reference gradients at
256 fixed interior query points, the operator error
is evaluated at the same 256 points.
The second-derivative columns report normalized root-mean-square
errors of centered finite differences along fixed grid lines, using
the scales $s_{\mathrm{FD},2,j}$ defined above. These measure agreement
of discrete derivatives rather than errors of the decoder's
automatically differentiated second derivatives. Each table entry is
the arithmetic mean of the corresponding errors of the individual samples, in percent.

\begin{table*}[t]
\centering
\scriptsize
\setlength{\tabcolsep}{3pt}
\renewcommand{\arraystretch}{1.2}
\begin{tabular}{@{}lrrrrrrrrr@{}}
\hline
& \multicolumn{2}{c}{Functions}
& \multicolumn{2}{c}{AD derivatives}
& \multicolumn{4}{c}{FD derivatives}
& Operator \\
\cline{2-3}\cline{4-5}\cline{6-9}\cline{10-10}
PDE family & $u$ & $f$
& $u_{\coordOne}$ & $u_{\coordTwo}$
& $u_{\coordOne}$ & $u_{\coordTwo}$ & $u_{\coordOne\coordOne}$ & $u_{\coordTwo\coordTwo}$
& \\
\hline
Poisson
& 0.1012 & 2.0998 & 0.7433 & 0.6396
& 0.6648 & 0.6403 & 7.4922 & 7.3029 & 7.7512 \\
Helmholtz
& 0.1333 & 2.0659 & 0.9465 & 0.8534
& 0.8992 & 0.8240 & 10.1386 & 8.9974 & 9.4620 \\
Advection--diffusion--reaction
& 0.1751 & 2.1216 & 1.3063 & 1.1594
& 1.1464 & 0.9487 & 7.9029 & 6.8074 & 9.6943 \\
Cubic reaction--diffusion
& 0.3297 & 2.2627 & 2.5257 & 2.3018
& 2.0677 & 1.8450 & 12.1084 & 13.5344 & 10.6971 \\
Quadratic--cubic reaction--diffusion
& 0.5190 & 2.3234 & 2.7818 & 2.6199
& 2.6749 & 2.2210 & 14.3355 & 11.6001 & 9.3996 \\
Advection with nonlinear reaction
& 0.1833 & 2.3167 & 1.4637 & 1.2406
& 1.2505 & 1.1656 & 8.3838 & 7.9410 & 8.5661 \\
\hline
\end{tabular}
\caption{Autoencoder validation: mean errors
(\%) for each PDE family. Functions and AD first derivatives use relative
$L^2$ errors. FD first and second derivatives use discrete relative
$L^2$-type errors: RMS errors along sampled grid lines, normalized by
the full-grid reference scales.
The last column is the relative $L^2$ error between the AD-evaluated
operator $\mathcal A[\widehat u]$ and the reference source $f$.}
\label{tab:autoencoder-validation-derivatives}
\end{table*}
\FloatBarrier

\subsection{Diffusion model training}
\label{app:edm-training}

\paragraph{Latent representation and normalization.}
We freeze the autoencoder and encode the complete
solution tuples. For each training pair $(\dataFunction_i,\dataPDE_i)$, let
\begin{equation}
\latentVar_i^{\mathrm{raw}}
=\encoder_{\encoderOptimalParameters}(\dataFunction_i)
\in\mathbb R^{\latentDim},
\qquad \latentDim=8192.
\end{equation}
The latent variable
contains 256 spatial tokens, each with 32 features for a total of 8192 dimensions.

Different latent coordinates can have different means and variances.
We therefore standardize each coordinate before adding diffusion noise.
For the $\nrData=90{,}000$ training examples, we compute for $j\in \{1,\ldots,\latentDim\}$
\begin{equation}
\begin{aligned}
\mu_j
&=\frac1{\nrData}\sum_{i=1}^{\nrData}\latentVar_{ij}^{\mathrm{raw}}, \qquad
s_j
=\sqrt{\frac1{\nrData-1}\sum_{i=1}^{\nrData}
       (\latentVar_{ij}^{\mathrm{raw}}-\mu_j)^2}+10^{-6}, \qquad
\latentVar_{ij}
=\frac{\latentVar_{ij}^{\mathrm{raw}}-\mu_j}{s_j}.
\end{aligned}
\end{equation}
The statistics are computed separately for every spatial token
and feature, pooling the training examples across all six PDE families.
They remain fixed throughout the training of the denoiser and the sampling.
Validation and test examples do not contribute to these statistics.
This transformation standardizes individual coordinates without
removing correlations between them.

Before decoding, we undo the latent standardization by multiplying
each coordinate by its stored scale and adding its stored mean.
The resulting latent variable is passed to the frozen decoder. This restores the latent variable
expected by the decoder and is separate from the normalization of
the solution and source term.

\paragraph{Equation and noise conditioning.}
We use the denoiser and equation encoder described in
\cref{app:architecture}. For each PDE instance $\dataPDE_i$,
the equation encoder processes the Polish representation
of the corresponding equation. Its output is added to the
noise-level embedding to condition the denoising transformer.
The dependence on $\dataPDE_i$ in the denoiser formulas below is
implemented through this equation encoder.
The same model is trained across all six PDE families,
without a separate family label or conditioning dropout.

\paragraph{Noise perturbation and EDM preconditioning.}
For each training example and update, we independently
sample a noise level and a Gaussian perturbation:
\begin{equation}
\log\noiseLevel\sim\mathcal N(-1.2,1.2^2),
\qquad
\noiseVar\sim\mathcal N(0,\idMatrix{\latentDim}),
\qquad
\latentVar_\noiseLevel=\latentVar_i+\noiseLevel\noiseVar.
\end{equation}
The noise-level distribution is not truncated.
The noise bounds used during sampling do not restrict the
noise levels encountered during training.

The denoiser estimates the clean latent variable from the noisy input
$\latentVar_\noiseLevel$. It combines a scaled copy of this input with a correction
predicted by a transformer, denoted by $G_{\theta_{\denoiser}}$.
We denote the resulting estimate of the clean latent variable by $\denoiser_{\theta_{\denoiser}}$.
Following the standard EDM construction of \cite{Karras2022},
we use
\begin{equation}
\begin{aligned}
\denoiser_{\theta_{\denoiser}}(\latentVar_\noiseLevel,\dataPDE_i,\noiseLevel)
={}&\frac{\latentVar_\noiseLevel}{1+\noiseLevel^2}+\frac{\noiseLevel}{\sqrt{1+\noiseLevel^2}}\,
G_{\theta_{\denoiser}}\left(
\frac{\latentVar_\noiseLevel}{\sqrt{1+\noiseLevel^2}},
\dataPDE_i,\frac{\log\noiseLevel}{4}
\right).
\end{aligned}
\end{equation}
Here $\noiseLevel_{\mathrm{data}}=1$ because the clean latent coordinates
have been standardized to approximately unit variance.

Before entering the transformer, the noisy latent variable is divided by
$\sqrt{1+\noiseLevel^2}$. This compensates for the increase in variance
caused by adding noise, keeping the network inputs at a comparable
scale throughout training.

The first term preserves most of the input when the noise is small.
As the noise increases, this contribution decreases and the
transformer's prediction receives greater weight.
All scaling factors are fixed functions of $\noiseLevel$.

The noise-level information $\log\noiseLevel/4$ is converted into
a vector using sine and cosine features followed by a
two-layer embedding network. Together with the equation
embedding, it allows the transformer to adapt its prediction
to the PDE instance and the amount of noise.

\paragraph{Training objective.}
The implemented objective uses the standardized latent variables and the
noise-dependent EDM weighting:
\begin{equation}
\begin{aligned}
\denoiserLoss(\denoiser_{\theta_{\denoiser}})
=\mathbb E\Bigg[
&\frac{1+\noiseLevel^2}{\noiseLevel^2}\,
\frac1{\latentDim}
\left\|
\denoiser_{\theta_{\denoiser}}(\latentVar_i+\noiseLevel\noiseVar,\dataPDE_i,\noiseLevel)-\latentVar_i
\right\|_2^2
\Bigg].
\end{aligned}
\end{equation}
The expectation is over the training example
$i\sim\mathcal U_{\{1,\ldots,\nrData\}}$ and the independent draws
of $\noiseLevel$ and $\noiseVar$. The squared error is averaged over
all 8192 latent coordinates and then over the minibatch.
Training follows the shares of the \PDE\ families in the data set, without
additional family reweighting.

The weight $(1+\noiseLevel^2)/\noiseLevel^2$ is the inverse square of the
output-scaling factor in the preconditioned denoiser.
Consequently, when the objective is expressed in terms of the
backbone output, this scaling cancels the noise-dependent multiplier
on its squared prediction error.

The denoising backbone and the equation encoder are optimized
jointly. The autoencoder and normalization statistics remain
fixed. No decoded PDE-residual penalty is included in the
diffusion training objective. Physics enters through the
training data, the equation conditioning
and the physics-informed training of the autoencoder.

\paragraph{Optimization and checkpoint selection.}
The training budget is 200 epochs using AdamW on four RTX 4090 GPUs.
The batch size is 16 per GPU, giving a global batch size of 64.
We use a constant learning rate of $10^{-4}$, weight decay
$10^{-4}$ and gradient-norm clipping at one.

After every update, we update an exponential moving
average of the denoiser parameters, including those of the
equation encoder:
\begin{equation}
\theta_{\mathrm{EMA}}
\gets
0.999\,\theta_{\mathrm{EMA}}
+0.001\,\theta_{\denoiser}.
\end{equation}
The EMA parameters are initialized from the initial network
parameters and are used for validation and for the sampling.
We evaluate the validation loss of the EMA parameters after the first epoch and after every fifth epoch on 30 validation samples per \PDE\ family and select the checkpoint with the lowest validation loss, averaged equally across the six \PDE\ families.

\subsection{Sampling}
\label{app:inference}
\paragraph{Observation and PDE losses.}
The observation operator $\measurementOperator$ returns the values of the observed function ($f$ in the forward problem and $u$ in the inverse problem) at the $\measurementDim=500$ observation points (see \cref{app:evaluation}).
Let $\widehat{\Functioninstance}=(\widehat u,\widehat f)$ denote the reconstructed
functions in physical units, that is, after the latent standardization and the normalization of the functions have been undone. The observation mismatch is
$\|\measurement-\measurementOperator(\widehat{\Functioninstance})\|_2^2$.
For the current collocation points $P$, the PDE loss is
\begin{equation}
\PDEloss(\widehat{\Functioninstance},\PDEinstance)
=
\frac{1}{|P|}
\sum_{\boldsymbol p\in P}
\left(
\mathcal A[\widehat u](\boldsymbol p)
-\widehat f(\boldsymbol p)
\right)^2,
\end{equation}
where $\mathcal A$ uses the known coefficients of the \PDE\ instance.
The residual involves both reconstructed functions; the complete
reference source is not used.

In the implementation the two losses in \cref{sampling} are normalized.
The observation loss is divided by the size of the observations, that is, $\gradObs$ is the gradient of
\begin{equation}
\frac{\|\measurement-\measurementOperator(\widehat{\Functioninstance})\|_2^2}
{\|\measurement\|_2^2+\measurementDim\,\varepsilon}
\end{equation}
with $\varepsilon=10^{-12}$.
The \PDE\ loss is replaced by its logarithm, that is, $\gradPDE$ is the gradient of $\log(\PDEloss(\widehat{\Functioninstance},\PDEinstance)+\varepsilon)$, which is given by
\begin{equation}
\nabla_{\latentVar}\bigl[\log\bigl(\PDEloss(\widehat{\Functioninstance},\PDEinstance)+\varepsilon\bigr)\bigr]
=\frac{\nabla_{\latentVar}\bigl[\PDEloss(\widehat{\Functioninstance},\PDEinstance)\bigr]}
{\PDEloss(\widehat{\Functioninstance},\PDEinstance)+\varepsilon}.
\end{equation}
The gradient of the PDE loss is thus divided by its current
value plus $\varepsilon$. This makes the normalized gradient
approximately invariant under rescaling of the PDE loss,
provided that both the original and the rescaled losses are
large compared with $\varepsilon$.
With these normalized losses the weights in \cref{sampling} are constants.
The observation weights are $\measurementGuidance=\LRMeasurement=1$ and the \PDE\ weights $\pdeGuidance$ and $\LRPDE$ are specified below.
The same normalization is used in the guided diffusion sampling and in the latent refinement.

\paragraph{Collocation points and spatial derivatives.}
We use 256 collocation points during diffusion sampling and
512 during latent refinement, drawing fresh points uniformly
from the domain at every Adam update.
First and second spatial derivatives of the decoded solution
are computed by automatic differentiation with respect to the
physical coordinates. Residuals are evaluated in chunks of
256 points, accumulating their contributions before each
Adam update.

\paragraph{Guided diffusion sampling.}
We use the Adam-before-Euler procedure in
\cref{sampling} with $\nrTimeDiscr=256$ diffusion steps and $\nrAdamSteps=4$ Adam updates per diffusion step. The noise schedule decreases from
$\noiseLevel_{\max}=80$ to $\noiseLevel_{\min}=0.002$, with uniformly
spaced cube roots of the positive noise levels, followed by
a terminal zero level, that is,
\begin{equation}
\noiseLevel_n=\Bigl(\noiseLevel_{\max}^{1/3}+\tfrac{n}{\nrTimeDiscr-1}\bigl(\noiseLevel_{\min}^{1/3}-\noiseLevel_{\max}^{1/3}\bigr)\Bigr)^{3}
\quad\text{for } n\in\{0,1,\ldots,\nrTimeDiscr-1\}
\qquad\text{and}\qquad
\noiseLevel_{\nrTimeDiscr}=0 .
\end{equation}
The last Euler step therefore replaces the latent variable by its denoised estimate.
Adam is used with its default moment parameters and keeps its state between the diffusion steps.
The Adam learning rate is $0.015$ for the forward problem
and $0.05$ for the inverse problem.
For the forward problem, the \PDE\ weight $\pdeGuidance$ is
$5\times10^{-3}$ for the Poisson, Helmholtz,
advection--diffusion--reaction and nonlinear-advection families,
and $10^{-2}$ for the cubic and quadratic--cubic
reaction families. On the Poisson and
Helmholtz benchmarks of DiffusionPDE (\cref{tab:results-benchmarks}), it is $3\times10^{-3}$.
For the inverse problem, we use $5\times10^{-4}$
across all families and benchmarks.

\paragraph{Latent refinement.}
Refinement optimizes the latent variable after the last diffusion step directly through
the frozen decoder, allowing both reconstructed functions to change.
We initialize a fresh Adam optimizer, resetting the moments
accumulated during diffusion sampling.
The forward problem uses 200 updates with learning rate
$0.01$ and \PDE\ weight $\LRPDE=10^{-4}$.
The inverse problem uses 500 updates with learning rate
$0.025$ and \PDE\ weight $\LRPDE=10^{-5}$.
The observation and PDE losses retain the normalization
described above throughout refinement.

\subsection{Evaluation and baselines}
\label{app:evaluation}

\paragraph{Test problems and observations.}
For each of the six \PDE\ families and each of the two tasks we use 500 test problems, which are obtained from solution tuples of the test data of this family.
For every test problem the $\measurementDim=500$ observation points are sampled uniformly at random without replacement among the interior points of the $256\times256$ grid on which the reference solution is stored, and the observations are the values of the observed function at these points.
\EQUIP{} and the \PINN\ baseline use the same test problems and the same observation points.
For every test problem \EQUIP{} generates one sample with one realization of the initial noise.

\paragraph{Errors.}
For a test problem with reference function $v\in\{u,f\}$ and reconstructed function $\widehat v$ we compute the relative $L^2$ error $\|\widehat v-v\|_2/\|v\|_2$ from the values of both functions on a uniform grid, and all tables report the arithmetic mean of these errors over the test problems in percent.
For the Helmholtz family the error is computed on the interior grid points, since the stored boundary values of $f$ are set to zero (see \cref{app:dataset-generation}), and for the other five families on the full grid.
The grid is the $256\times256$ grid of the reference solutions for the six \PDE\ families and the $128\times128$ grid of the data for the benchmarks of DiffusionPDE and for the timing experiments. In either case, evaluating the errors on a $128\times128$ or a
$256\times256$ grid yields the same results to within $0.001$
percentage points.

\paragraph{PINN baseline.}
For every test problem we fit a separate coordinate-based neural network which receives the spatial coordinates $(\coordOne,\coordTwo)$ and predicts both functions $u$ and $f$.
The network has four hidden layers of width 128 with $\tanh$ activation and two outputs, and the output for $u$ is multiplied by $16\coordOne(1-\coordOne)\coordTwo(1-\coordTwo)$, which enforces the homogeneous Dirichlet condition exactly.
The objective is the mean squared error at the 500 observations plus the weighted mean squared \PDE\ residual at 2,048 collocation points, which are sampled uniformly from the domain at every update and at which the derivatives are computed by automatic differentiation.
The known coefficients of the \PDE\ instance enter the \PDE\ residual.
We use 30,000 Adam updates with moment parameters $(0.9,0.999)$, 100 warm-up updates, and an exponential decay of the learning rate by the factor $0.9$ every 6,000 updates.
The learning rates and the weights of the \PDE\ residual are fixed for each \PDE\ family and task and are given in \cref{tab:pinn-hyperparameters}, where the values for the Poisson family were selected on eight validation samples.
The matched-time column of \cref{tab:results-families} reports the error of the \PINN\ after the number of Adam updates which it completes within the time that \EQUIP{} needs for the same test problems.
These are approximately $6{,}600$ updates in the forward problem and $8{,}900$ updates in the inverse problem, measured for batches of $100$ test problems on one NVIDIA RTX 4090.

\begin{table}[H]
\centering
\small
\renewcommand{\arraystretch}{1.15}
\begin{tabular}{@{}llcc@{}}
\hline
PDE family & Task & Learning rate & PDE weight \\
\hline
Poisson & Forward & $3\times10^{-4}$ & $10^{-1}$ \\
Poisson & Inverse & $10^{-3}$ & $10^{-3}$ \\
Helmholtz & both & $10^{-3}$ & $10^{-6}$ \\
Advection--diffusion--reaction & both & $3\times10^{-4}$ & $10^{-2}$ \\
Cubic reaction--diffusion & both & $10^{-3}$ & $10^{-2}$ \\
Quadratic--cubic reaction--diffusion & both & $10^{-3}$ & $10^{-2}$ \\
Advection with nonlinear reaction & both & $3\times10^{-4}$ & $10^{-2}$ \\
\hline
\end{tabular}
\caption{Learning rates and weights of the \PDE\ residual of the \PINN\ baseline.}
\label{tab:pinn-hyperparameters}
\end{table}

\paragraph{Benchmarks of DiffusionPDE.}
The test problems of \cref{tab:results-benchmarks} are taken from the test data released by DiffusionPDE \cite{huang2024diffusionpde}, which are given on a $128\times128$ grid.
DiffusionPDE writes the two equations as $\Delta u=a$ and $\Delta u+k^2u=a$ with $k=1$, which corresponds to $f=-a$ in our notation.
As for the six \PDE\ families, 500 values of one of the two functions are observed, the error of the other function is reported, and the error is computed on the full grid for the Poisson equation and on the interior grid points for the Helmholtz equation.
Our errors in the inverse and forward problems are means over 500 test problems per equation.
The errors of the other methods in \cref{tab:results-benchmarks} are taken from the literature.
The row of DiffusionPDE is the reproduction with the official code and weights which is reported in Table~13 of \cite{yao2025guided}, whereas \cite{huang2024diffusionpde} itself reports $4.5\%$, $20.0\%$, $8.8\%$, and $22.6\%$.
The row of FunDPS is taken from Table~1 of \cite{yao2025guided} (500 sampling steps), the row of Equi-FunDPS from Table~5 of \cite{tolooshams2025equireg}, the row of PISD from Tables~1 and~2 of \cite{gallon2026physics}, the row of DDIS from Table~2 of \cite{lin2026decoupled} (configuration with the largest time budget), and the row of SCOPE from Table~1 of \cite{xu2026scope} (model SCOPE--SP-10M).

\paragraph{Timing.}
The timing experiments in \cref{tab:latency} and \cref{fig:timing} use test problems of the Poisson benchmark of DiffusionPDE with 500 observations of $u$ and are run on one NVIDIA RTX 4090 with a memory budget of 25~GB.
We use ten test problems for batch sizes up to 10 and 100 test
problems for larger batch sizes.
\EQUIP{} uses the settings of the inverse problem in \cref{app:inference}, the \PINN\ baseline uses 30,000 updates, and FunDPS and DiffusionPDE are run with their released code and model weights, FunDPS with 500 sampling steps.
The time in \cref{tab:latency} is the median over ten runs, each of which solves a single test problem.
For batch size $B$ the batch time in \cref{fig:timing} is the median time for $B$ test problems which are solved together, and the throughput divides the number of solved test problems by the total time.
The measured time covers the complete solution of the test problems, including all sampling or optimization steps and the evaluation of both functions on the grid, and excludes the loading of the model weights and of the data and the computation of the errors.
Every configuration is run in a fresh process after a warm-up.
The peak memory is the peak memory of the device during the timed runs, including the model weights.
FunDPS exceeds the memory budget at batch size 20 and DiffusionPDE at batch size 7.

\newpage

\end{document}